\documentclass[11pt,a4paper]{article}

\usepackage[T1]{fontenc}
\usepackage[utf8]{inputenc}
\usepackage[numbers,sort&compress]{natbib}
\usepackage[english]{babel}
\usepackage{lmodern}
\usepackage{mathpazo}
\usepackage{microtype}
\usepackage{amsmath,amssymb,amsthm,mathtools,bm}
\usepackage{booktabs,array,tabularx,multirow}
\usepackage{graphicx}
\usepackage{enumitem}
\usepackage{geometry}
\usepackage{amsmath}
\usepackage{hyperref}
\usepackage{tikz}
\usepackage{xcolor}
\usepackage{float}
\usetikzlibrary{arrows.meta,positioning,fit,backgrounds,calc}
\hypersetup{colorlinks=true,linkcolor=black,citecolor=blue,urlcolor=blue}
\allowdisplaybreaks
\graphicspath{{figures/}}

\usepackage[section]{placeins}

\newtheorem{definition}{Definition}[section]
\newtheorem{proposition}[definition]{Proposition}
\newtheorem{theorem}[definition]{Theorem}

\newcommand{\R}{\mathbb{R}}
\newcommand{\N}{\mathbb{N}}

\newcommand{\softplus}{\operatorname{softplus}}
\newcommand{\clamp}{\operatorname{clamp}}
\newcommand{\unfold}{\operatorname{unfold}}

\newcommand{\SiLU}{\operatorname{SiLU}}

\definecolor{iofill}{RGB}{241,245,249}      
\definecolor{iodraw}{RGB}{51,65,85}        
\definecolor{opfill}{RGB}{239,246,255}      
\definecolor{opdraw}{RGB}{30,64,175}       
\definecolor{polyfill}{RGB}{238,242,255}    
\definecolor{polydraw}{RGB}{55,48,163}      
\definecolor{aggfill}{RGB}{240,253,250}     
\definecolor{aggdraw}{RGB}{15,118,110}      
\definecolor{groupdraw}{RGB}{71,85,105}

\title{\textbf{EA-ChebyKANConv: A Kolmogorov--Arnold Convolutional Layer with Learnable Local Normalisation for Image Classification and Physics-Informed PDE Solving}}

\author{
E. Simon Njitchoua$^{b}$
\and
H. Donfack$^{c}$
\and
P. Njionou Sadjang$^{*,a,b}$
}

\date{}

\begin{document}

\maketitle

\begin{center}
\small
$^{a}$ Department of Common Core, National Higher Polytechnic School,
University of Douala, Cameroon\\
$^{b}$ Laboratory of Computer Sciences, Data Sciences and Artificial Intelligence,
National Higher Polytechnic School, University of Douala, Cameroon\\
$^{c}$ University of Bamenda, Cameroon
\end{center}

\begingroup
\renewcommand{\thefootnote}{*}
\footnotetext[1]{Corresponding author: njionou@gmail.com.}
\endgroup

\begin{abstract}
We present \texttt{EA-ChebyKANConv}, a local convolutional layer that improves \texttt{ChebyKAN} by representing the univariate transformations associated with the components of a neighbourhood by finite expansions in Chebyshev polynomials of the first kind. Each component is normalised by a learnable shift and scale, then projected onto the polynomial basis; the contributions are aggregated by means of trainable coefficients. We establish the tensor formulation of the layer and analyse its additive structure, its parameter cost and its main numerical properties, showing how this parameterisation improves image classification performance while reducing the parameter cost compared with the dense \texttt{ChebyKAN} baseline (see subsubsection~\ref{subsubsec:results}, \emph{Results and discussion}). The method is positioned with respect to Chebyshev-based KANs, convolutional KANs and existing physics-informed networks, from which it differs by its local convolutional parameterisation. Its evaluation is considered in two complementary but independent settings: image classification on Fashion-MNIST and EuroSAT, on the one hand, and the solution of partial differential equations, on the other. For this second setting, we define an experimental variant, \texttt{EA-ChebyKANConv-PICN}, which integrates \texttt{EA-ChebyKANConv} into the generator module of the Physics-Informed ConvNet while preserving the fixed differential operators and the interpolation mechanism of the reference PICN.
\end{abstract}


\medskip


\vspace{2mm}

\noindent\rule{\textwidth}{0.4pt}

\section{Introduction}

Convolutional neural networks (CNNs) occupy an important place in computer vision, in particular for classification, detection and pattern recognition tasks. Their effectiveness rests notably on three principles: local connectivity, parameter sharing and the hierarchical construction of representations. In a classical convolutional layer, a kernel scans the spatial domain of the input and computes, at each position, a linear combination of the values contained in the corresponding neighbourhood. This operation is generally followed by a nonlinear activation function. Classical convolution thus remains a linear operator with respect to the values of the patch before this activation is applied. This structure has contributed greatly to the success of image recognition architectures, from the earliest character recognition systems to modern residual networks \citep{lecun1998,he2016}.

Another way of constructing nonlinear transformations is proposed by Kolmogorov-Arnold networks (KANs). The Kolmogorov--Arnold representation theorem establishes, under appropriate assumptions, that a continuous function of several variables defined on a compact set can be represented from compositions of continuous univariate functions and addition operations \citep{kolmogorov1957,arnold1957}. Modern KAN architectures take inspiration from this result by associating learnable univariate functions with the connections of the network, rather than limiting connections to scalar weights and nonlinearities to fixed functions at the nodes. In the initial formulation of Liu et al., the univariate functions are notably parameterised using spline bases \citep{liu2025}. It is important, however, to distinguish the mathematical theorem from its numerical realisation: the representation theorem does not guarantee, by itself, that a given finite architecture will be easier to optimise, more accurate or less costly than a conventional network. These properties depend on the family of functions chosen, on the depth, width, data and training procedure.

Polynomials constitute another family of basis functions for constructing learnable univariate transformations. Among them, Chebyshev polynomials of the first kind have useful properties in numerical approximation: an explicit trigonometric representation, a three-term recurrence relation, an orthogonality relation on $[-1,1]$ for a given weight and well-studied approximation properties \citep{mason2002,trefethen2013}. A univariate function can thus be represented by a finite sum of Chebyshev polynomials, whose coefficients are optimised for a task. Unlike a spline representation, the polynomial basis functions are fixed; learning concerns the coefficients of their combination and, in the present formulation, the normalisation parameters of the inputs.

The combination of KAN and convolutional principles has already been studied. Bodner, Tepsich, Spolski and Pourteau introduced \emph{Convolutional Kolmogorov-Arnold Networks}, in which the transformations associated with the elements of local neighbourhoods are represented using learnable functions based on splines, with a SiLU component in their parameterisation \citep{bodner2024}. The authors evaluate their architectures on MNIST and Fashion-MNIST. Their study reports notably competitive performance compared with classical CNNs, with, for some configurations, a reduction in the number of parameters. This study provides a direct precedent for the use of KAN transformations in convolutional operations and justifies the choice of Fashion-MNIST as a comparison benchmark. It does not, however, constitute a validation of the polynomial parameterisation studied here: a spline basis and a Chebyshev basis define different families of functions, with parameters, numerical behaviours and computational costs that are not interchangeable.

The present work therefore studies the following question: can one construct a Kolmogorov-Arnold-type convolutional layer in which the univariate functions associated with the components of a patch are represented by finite expansions in Chebyshev polynomials? To answer this question, we define \emph{EA-ChebyKANConv}. The layer extracts local neighbourhoods from the input, applies a learnable normalisation to each of their components, evaluates a Chebyshev basis up to a fixed maximal degree, then aggregates the polynomial responses using trainable coefficients. The construction thus preserves the principle of a sum of univariate transformations over the components of a neighbourhood, while substituting an explicit polynomial representation for the spline representation.

In particular, the orthogonality of Chebyshev polynomials is defined with respect to the weight $(1-x^2)^{-1/2}$ on $[-1,1]$; it means neither that the activations arising from images follow this measure, nor that the learned coefficients become statistically independent. Likewise, the property $\lvert T_k(x) \rvert \leq 1$ on $[-1,1]$ bounds the values of the polynomials, but does not guarantee that their derivatives remain uniformly bounded as the degree increases. Finally, numerical clipping can locally cancel the gradient when the input reaches a saturation bound. These points justify a precise mathematical definition as well as a separate analysis of the representation, the number of parameters and the numerical behaviour.

The choice of Fashion-MNIST is directly linked to the work of Bodner et al. This dataset contains 70\,000 greyscale images of size $28\times28$, divided into ten clothing categories~\citep{xiao2017}. It makes it possible to study image classification in a standardised setting and to situate the results of EA-ChebyKANConv2d with respect to the literature devoted to KAN convolutions. A valid experimental comparison will nevertheless have to control the overall architecture, the data splits, the augmentations, the random seeds, the training budget and the hardware conditions. The results published by Bodner et al. will therefore be used as bibliographic reference points, and not as substitutes for measurements obtained from our own implementation.

Finally, work on physics-informed convolutional networks constitutes a relevant context for understanding the range of possible applications of learnable convolutional operators. In particular, the \emph{Physics-Informed ConvNet} (PICN) of Shi, Zeng and Liang separates the generation of a physical field by a convolutional network, the estimation of derivatives by finite-difference filters and the evaluation of constraints on possibly irregular domains \citep{shi2024}. We present its mathematical structure here in order to situate convolutional approaches within scientific machine learning. In the present work, PICN also constitutes the methodological setting for a PDE evaluation of the EA-ChebyKANConv-PICN variant, which modifies only the field generator and preserves the fixed differential operators as well as the bilinear interpolation.

The contributions of the paper are thus limited to a single architectural proposal, EA-ChebyKANConv, and to its mathematical and experimental study:
\begin{enumerate}[label=(\roman*)]
\item an explicit tensor definition of a KAN convolutional layer parameterised by a Chebyshev basis, including patch extraction, learnable normalisation and polynomial aggregation;
\item an analysis of the functional structure of the layer, of its degree-zero coefficients, of its number of parameters and of its computational costs;
\item a discussion of the orthogonality and boundedness properties of the basis, distinguishing the mathematical properties from their effective consequences during training;
\item a comparison protocol on Fashion-MNIST and EuroSAT, motivated by the work of Bodner et al., making it possible to compare the proposed layer with classical convolutions and, if a faithful reproduction is available, with existing KAN convolutions;
\item a separate evaluation protocol on PDEs in the PICN setting, where EA-ChebyKANConv-PICN denotes only the experimental integration of EA-ChebyKANConv into the PICN generator, without constituting a second, independent architectural contribution.
\end{enumerate}

\section{Literature Review}\label{sec:background}
\subsection{Chebyshev, KAN and Image Convolution}

\subsubsection{Chebyshev Polynomials of the First Kind}

\begin{definition}
The Chebyshev polynomial of the first kind and of degree $n\in\N_0$ is the polynomial $T_n:[-1,1]\to\R$ defined by
\begin{equation}
T_n(x)=\cos(n\arccos x),\qquad x\in[-1,1].
\label{eq:chebdef}
\end{equation}
Equivalently, $T_n(\cos\vartheta)=\cos(n\vartheta)$ for $\vartheta\in[0,\pi]$.
\end{definition}

The first polynomials of this family are
\begin{align*}
T_0(x)&=1, & T_1(x)&=x, & T_2(x)&=2x^2-1,\\
T_3(x)&=4x^3-3x, & T_4(x)&=8x^4-8x^2+1.
\end{align*}
They satisfy the three-term recurrence relation
\begin{equation}
T_{n+1}(x)=2xT_n(x)-T_{n-1}(x),\qquad n\geq1,
\label{eq:recurrence}
\end{equation}
with $T_0(x)=1$ and $T_1(x)=x$. This relation is particularly interesting for implementation: it makes it possible to evaluate the polynomials successively without explicitly computing $\arccos(x)$.

The family $(T_n)_{n\geq0}$ is orthogonal on $[-1,1]$ for the weight $w(x)=(1-x^2)^{-1/2}$. More precisely,
\begin{equation}
\int_{-1}^{1}T_m(x)T_n(x)\frac{dx}{\sqrt{1-x^2}}
=\begin{cases}
\pi, &m=n=0,\\[1mm]
\dfrac{\pi}{2}, &m=n\geq1,\\[1mm]
0, &m\neq n.
\end{cases}
\label{eq:orthogonality}
\end{equation}
Moreover, the trigonometric definition implies
\begin{equation}
|T_n(x)|\leq1,\qquad x\in[-1,1].
\label{eq:bounded}
\end{equation}
The derivative of the Chebyshev polynomial is
\begin{equation}
T_n'(x)=n\,U_{n-1}(x),\qquad n\geq1,
\label{eq:derivative}
\end{equation}
where $U_{n-1}$ denotes the Chebyshev polynomial of the second kind. In particular,
$\max_{x\in[-1,1]}|T_n'(x)|=n^2$. The values of the polynomials are therefore bounded on the interval, but their derivatives are not uniformly bounded as the degree increases.

Under appropriate regularity assumptions, a continuous function can be approximated on $[-1,1]$ by a truncated Chebyshev series. For a maximal degree $D$, this approximation takes the form
\begin{equation}
f_D(x)=\sum_{k=0}^{D}c_kT_k(x).
\label{eq:chebexpansion}
\end{equation}
In classical approximation problems, the coefficients can be computed by projection or interpolation. In a learnable neural layer, they are optimised with respect to a loss function associated with the task. The orthogonality of the basis is a property of its weighted inner product; it does not automatically imply the statistical independence of the learned coefficients under an arbitrary data distribution.

\subsubsection{KAN Networks and Polynomial Parameterisations}

\begin{theorem}[Kolmogorov-Arnold Representation Theorem]
\label{def:kolmogorov_arnold}
Let $n \ge 1$ be an integer and $f : [0,1]^n \to \mathbb{R}$ a continuous multivariate function. There exist continuous univariate functions $\phi_{q,p} : [0,1] \to \mathbb{R}$ (for $p \in \{1,\dots,n\}$ and $q \in \{1,\dots,2n+1\}$) and continuous univariate functions $\Phi_q : \mathbb{R} \to \mathbb{R}$ such that:
\begin{equation}
f(x_1, \dots, x_n) = \sum_{q=1}^{2n+1} \Phi_q\!\left( \sum_{p=1}^{n} \phi_{q,p}(x_p) \right), \qquad \forall \mathbf{x} = (x_1, \dots, x_n) \in [0,1]^n.
\label{eq:ka_theorem_def}
\end{equation}
\end{theorem}

The Kolmogorov-Arnold representation theorem constitutes the theoretical foundation to which KAN architectures refer. In a modern formulation inspired by~\eqref{eq:ka_theorem_def}, the learnable univariate functions are placed on the connections of the network. The realisation of Liu et al. notably uses functions parameterised by spline bases \citep{liu2025}. It should be recalled that the representation theorem concerns the existence of certain functional decompositions; it does not guarantee that a finite architecture, trained with a limited number of parameters and data, reproduces exactly every target function.

An important branch of this literature is constituted by Chebyshev-KANs, sometimes called \emph{ChebyKAN}. In this family, each univariate function associated with a connection of the network is represented by a finite combination of Chebyshev polynomials of the first kind, of the form $\phi(x)=\sum_{k=0}^{D}c_kT_k(\widetilde{x})$, where the coefficients $c_k$ are learned and where the input is brought back into the definition interval of the basis. Sidharth et al. present this parameterisation as a polynomial alternative to the spline functions of KANs and study it for the approximation of nonlinear functions, the generation of fractals and the classification of handwritten digits on MNIST \citep{sidharth2024}. This work constitutes a direct antecedent for the choice of a Chebyshev basis in learnable univariate functions. It does not, however, define the convolutional layer studied here: the network structure, the organisation of the inputs and the local operation on image patches are different. In this work, the image classification evaluation concerns exclusively Fashion-MNIST. In particular, the results published in the literature (notably those of Bodner et al.) serve only as contextual reference points and are not used as substitutes for measurements obtained from our own experimental protocol.

Other works have since studied the association between Chebyshev bases and KAN architectures, in particular for physical problems. Guo et al. propose ChebPIKAN, a physics-informed KAN network that uses Chebyshev polynomials to address several fluid mechanics problems, including Burgers, Allen-Cahn, Helmholtz and two-dimensional flows \citep{guo2025chebpikan}. Zhang et al. develop AC-PKAN, which starts from Chebyshev1KAN layers and associates them with internal attention mechanisms as well as adaptive weighting of the loss terms; this method belongs to KAN-based PINNs and does not constitute a local spatial convolution of the EA-ChebyKANConv type \citep{zhang2026acpkan}. These works are particularly close in the choice of the polynomial basis, but their object, their organisation of the inputs and their learning mechanisms differ from the layer defined in the present paper.

It is also appropriate to distinguish methods that use Chebyshev in a PINN setting without being Chebyshev-KANs. The CS-PINNs of Chen et al. combine Chebyshev spectral approximation and Sobolev regularisation, while the work of Yin et al. studies Chebyshev spectral networks for solving PDEs \citep{chen2025cspinn,yin2024chebspectral}. They constitute relevant references for the use of polynomial bases in scientific machine learning, but they do not define the same parameterisation of learnable univariate functions on the edges of a KAN.

Finally, convolutional KAN architectures for vision are not limited to the spline convolution of Bodner et al. KAConvNet proposes another organisation of the KAN convolution, based on functional aggregation within channels and mixing between channels; this architecture is not a Chebyshev-based convolution and must be considered as a distinct architectural comparator \citep{liu2026kaconvnet}. The distinction is therefore threefold: Chebyshev-based KANs for approximation or PDEs, KAN convolutions for vision, and the local convolutional layer defined here by equation (\ref{eq:cheby_output_flat}). To our bibliographic knowledge at the time of writing, the contribution claimed in this paper is precisely this local convolutional formulation with component-wise normalisation and Chebyshev polynomial aggregation; it claims neither the invention of Chebyshev-KANs nor that of Chebyshev-based PINNs.

\subsubsection{KAN Convolutions and the Choice of Fashion-MNIST}

For a classical convolution with a single output, a flattened patch
$\{x_i\}_{i=1}^{P}$ is transformed by a weighted sum
$\sum_{i=1}^{P}w_ix_i+b$. In a KAN-type construction, each scalar weight is replaced by a univariate function $\phi_i$, so that the local output is written $\sum_{i=1}^{P}\phi_i(x_i)$. For several input and output channels, the same principle is applied to the flattened components of the receptive field.

Bodner et al. propose a KAN convolution in which a function associated with a position of the kernel combines a spline component and a SiLU component. A representative expression of their parameterisation is
\begin{equation}
\phi(x)=w_1\,\operatorname{spline}(x)+w_2\,\SiLU(x),
\label{eq:bodnerphi}
\end{equation}
where the spline component is constructed from B-spline basis functions and trainable control coefficients \citep{bodner2024}.

In a KAN convolution, the kernel slides over the image, applies the corresponding activation function $\phi_{ij}$ to the corresponding pixel $a_{kl}$ and computes the output pixel as the sum of the terms $\phi_{ij}(a_{kl})$. Let $\mathbf{K} \in \mathbb{R}^{N \times M}$ be a KAN kernel and an image represented in matrix form by:
\begin{equation}
\mathrm{Image} =
\begin{bmatrix}
a_{11} & a_{12} & \cdots & a_{1p} \\
a_{21} & a_{22} & \cdots & a_{2p} \\
\vdots & \vdots & \ddots & \vdots \\
a_{m1} & a_{m2} & \cdots & a_{mp}
\end{bmatrix}.
\label{eq:kan_conv_image}
\end{equation}
A KAN convolution is then defined by equation~\eqref{eq:kan_conv_def}:
\begin{equation}
(\mathrm{Image} * \mathbf{K})_{i,j} = \sum_{k=1}^{N} \sum_{l=1}^{M} \phi_{kl}(a_{i+k,j+l}).
\label{eq:kan_conv_def}
\end{equation}

Consider an example in matrix form with a KAN kernel of size $2 \times 2$:
\begin{equation*}
\mathrm{Kernel~KAN} =
\begin{bmatrix}
\phi_{11} & \phi_{12} \\
\phi_{21} & \phi_{22}
\end{bmatrix},
\end{equation*}
for which the convolution product is written:
\begin{equation}
\mathrm{Image} * \mathrm{Kernel~KAN} =
\begin{bmatrix}
\phi_{11}(a_{11}) + \phi_{12}(a_{12}) + \phi_{21}(a_{21}) + \phi_{22}(a_{22}) & \cdots & r_{1(p-1)} \\
\phi_{11}(a_{21}) + \phi_{12}(a_{22}) + \phi_{21}(a_{31}) + \phi_{22}(a_{32}) & \cdots & r_{2(p-1)} \\
\vdots & \ddots & \vdots \\
\phi_{11}(a_{m1}) + \phi_{12}(a_{m2}) + \phi_{21}(a_{(m+1)1}) + \phi_{22}(a_{(m+1)2}) & \cdots & r_{m(p-1)}
\end{bmatrix}.
\label{eq:kan_conv_example}
\end{equation}

 Their approach also addresses the question of activations located outside the spline grid and discusses the use of batch normalisation. This architecture is therefore not equivalent to a finite expansion in Chebyshev polynomials: the basis functions, their support, their parameterisation and their behaviour outside the grid differ.

The experiments of Bodner et al. on Fashion-MNIST constitute a particularly relevant precedent for our study. The published results compare several configurations of CNNs and KAN convolutions by means of accuracy, precision, recall, F1 score, number of parameters and training time per epoch. These values describe the architectures and the protocol of the authors. They are reported in this paper only as results from the literature; they must in no case be presented as measurements obtained with EA-ChebyKANConv. A direct comparison requires either reproducing their code and configuration, or a comparison clearly qualified as an inter-study comparison.

Another lineage, distinct from KANs, uses Chebyshev polynomials to construct spectral convolutions on graphs. ChebNet, introduced by Defferrard et al., approximates a spectral filter by a truncated polynomial expansion in Chebyshev polynomials applied to the suitably rescaled graph Laplacian. This expression avoids the explicit computation of the complete spectral decomposition and leads to an operator localised to a neighbourhood whose range depends on the polynomial order \citep{defferrard2016}. He, Wei and Wen then reexamine this construction with ChebNetII. Their analysis highlights the possible limitations of directly learning the spectral coefficients of ChebNet and proposes a parameterisation based on Chebyshev interpolation at Chebyshev nodes; this reformulation aims in particular to better control the approximation of the filter and to reduce the Runge phenomenon \citep{chebnetii2022}. These two models are graph neural networks: the polynomials are applied to a Laplacian and filter signals defined on the vertices. Despite the term ``convolution'' in their name, their operation is not a two-dimensional spatial convolution applied to patches of an image grid. ChebNet and ChebNetII are therefore cited here as antecedents of the use of Chebyshev polynomial bases in deep learning, and not as KAN methods, comparable image classification architectures or proofs of performance on Fashion-MNIST.
\subsection{PINNs and Physics-Informed Convolutional Networks}

Spectral approximation methods and orthogonal bases provide a broader numerical framework for analysing the properties of polynomial expansions \citep{trefethen2000,canuto2006}. The properties of the basis must be evaluated in the effective distribution of the inputs, rather than deduced from theoretical orthogonality alone.

For PDEs, the optimisation limitations of PINNs have been documented through gradient imbalances, convergence difficulties and neural tangent kernel analysis \citep{wang2021,krishnapriyan2021,wang2022ntk,cuomo2022}. The ChebPIKAN and AC-PKAN works constitute direct antecedents for the use of Chebyshev polynomials in physics-informed KANs \citep{guo2025chebpikan,zhang2026acpkan}. They must not, however, be assimilated to PICN: their formulations rest on KAN/PINN architectures and loss mechanisms that do not necessarily reproduce the convolutional generator, the fixed finite-difference filters and the bilinear interpolation of PICN. CS-PINNs and Chebyshev spectral networks provide additional numerical context, without being convolutional KANs \citep{chen2025cspinn,yin2024chebspectral}. Domain decomposition extensions and variational formulations have been developed to address more complex problems \citep{jagtap2020,kharazmi2021}. Differentiable computing and PDE-solving libraries facilitate reproducibility, but do not replace the specification of operators, boundary conditions and numerical tolerances \citep{lu2021deepxde,baydin2018,paszke2019}. Operator learning methods, including DeepONet and the Fourier Neural Operator, constitute a neighbouring but distinct paradigm from the approximation of a field by PICN \citep{lu2021deeponet,li2021fno}.

Data-driven scientific computing provides a general context for these hybrid approaches between numerical models and learning; it does not, however, replace the validation of the physical operators used in each experiment \citep{kutz2013}. Reference numerical schemes must be chosen independently of the learned network. Finite-difference schemes and spectral methods constitute the necessary numerical references for constructing or verifying reference solutions \citep{leveque2007,fornberg1988,trefethen2000,canuto2006}. Details of initialisation, optimisation and automatic differentiation must also be made explicit, since they influence the comparison of architectures \citep{kingma2015,he2015init,nocedal2006}. The work of Drokin on KAN convolutions completes the architectural comparisons beyond the spline parameterisation of Bodner et al. alone \citep{drokin2024}.

\subsubsection{Physics-Informed ConvNet (PICN): Formulation and Scope of the Extension}

Shi, Zeng and Liang introduce the Physics-Informed ConvNet (PICN) for the approximation of physical fields from physical information and, depending on the case, from observed data. The model must not be confused with a fully connected PINN; PINNs and their optimisation limitations are described in the foundational works and review analyses of Raissi et al. and Karniadakis et al. \citep{raissi2019,karniadakis2021}. Its architecture explicitly separates three modules: (i) a field generator comprising a deconvolution layer that produces a hidden field from a constant input, followed by a learnable convolutional layer; (ii) a differential part consisting of pre-trained convolutional filters corresponding to finite-difference schemes; (iii) a linear interpolation network, bilinear in the two-dimensional case, which makes it possible to evaluate the field and its derivatives at observation or boundary coordinates that do not coincide with grid nodes. This organisation is central to the original paper and must be preserved for any comparison that claims to reproduce PICN \citep{shi2024}.

In the general formulation of Shi et al., the scalar field $u(\mathbf{x})$ satisfies a nonlinear differential equation written in the form $\mathcal{T}[u]=0$ in the domain $\Omega$, with Dirichlet and/or Neumann boundary conditions. In the two-dimensional case, the inputs of the operator may include $u$, $u_x$, $u_y$, $u_{xx}$, $u_{xy}$ and $u_{yy}$. The generator produces a discrete field $\widehat U$. The differential fields are then computed by convolution with fixed kernels arising from finite differences. As an example, the Laplacian on a uniform Cartesian grid of step $h$ is approximated by
\begin{equation}
\Delta_h \widehat U_{i,j}=\frac{1}{h^2}\left(\widehat U_{i+1,j}+\widehat U_{i-1,j}+\widehat U_{i,j+1}+\widehat U_{i,j-1}-4\widehat U_{i,j}\right),
\label{eq:picn_laplacian}
\end{equation}
which corresponds to the fixed kernel
\begin{equation}
K_{\Delta}=\frac{1}{h^2}\begin{pmatrix}0&1&0\\1&-4&1\\0&1&0\end{pmatrix}.
\end{equation}
The derivative filters are therefore not free parameters of the generator. Their form, scale, boundary conventions and possible pre-training must be identical in PICN and EA-ChebyKANConv-PICN.

For points $\mathbf{x}_q=(x_q,y_q)$ that are not located on the grid, PICN uses bilinear interpolation from the four nodes surrounding the point. Denoting by $(x_i,y_j)$ the lower-left corner of the cell, $\alpha=(x_q-x_i)/h_x$ and $\beta=(y_q-y_j)/h_y$, the interpolation of the field is written
\begin{align}
\mathcal I_h[\widehat U](x_q,y_q)={}&(1-\alpha)(1-\beta)\widehat U_{i,j}+\alpha(1-\beta)\widehat U_{i+1,j}\\
&+(1-\alpha)\beta\widehat U_{i,j+1}+\alpha\beta\widehat U_{i+1,j+1}.
\label{eq:picn_bilinear}
\end{align}
The same interpolation principle is applied to the differential fields when the terms of the operator or the conditions are evaluated off-grid. This component is essential for irregular boundaries; it must not be removed in a reproduction of PICN.

The PICN loss function combines the residuals of the governing equation and the physical conditions. With $\widehat{\mathcal T}$ the discrete operator constructed from the differential fields, a generic expression consistent with this decomposition is
\begin{equation}
\mathcal L_{\mathrm{PICN}}=\lambda_G\mathcal L_G+\lambda_{\Gamma_1}\mathcal L_{\Gamma_1}+\lambda_{\Gamma_2}\mathcal L_{\Gamma_2}+\lambda_R\mathcal L_R,
\label{eq:picn_loss_components}
\end{equation}
where $\mathcal L_G$ penalises the residual of the equation in the domain, $\mathcal L_{\Gamma_1}$ and $\mathcal L_{\Gamma_2}$ correspond respectively to the Dirichlet and Neumann conditions when present, and $\mathcal L_R$ represents a possible error on the observations. Terms absent from the problem considered are omitted. This synthetic expression does not replace the discrete definitions and normalisations specific to each case of Shi et al.; they must be taken from the corresponding equation and protocol.

\paragraph{Definition of EA-ChebyKANConv-PICN.} In the proposed study, the name EA-ChebyKANConv-PICN denotes an experimental variant of PICN in which one or more learnable convolutions of the field generation module are replaced by EA-ChebyKANConv. The initial deconvolution, the fixed differential filters, the finite-difference operators, the bilinear interpolation, the physical conditions, the loss evaluation points and the boundary rules are preserved as identically as possible. Any difference imposed by the implementation must be recorded. In the experiments reported in Section~\ref{sec:pde_experiments}, however, the EA architectures are smaller and shallower than the PICN baselines (fewer channels and layers), so layer type is confounded with depth and width: the comparison is between architectures, not a single-factor replacement of the convolution type. It would be incorrect to call EA-ChebyKANConv-PICN an architecture that learns the differential filters, removes the interpolation or simultaneously modifies the generator and the physical operators without isolating these changes.

The original paper evaluates several configurations: a nonlinear ordinary differential equation with sinusoidal nonlinearity, two-dimensional problems involving the Laplacian and a squared-sine operator, the nonlinear Schr\"odinger equation with a complex solution, irregular domains (notably star-shaped and bird-shaped), as well as operator identification and field reconstruction from noisy observations \citep{shi2024}. The reproduction must select and describe precisely the cases actually executed; the results and hyperparameters of Shi et al. must never be presented as those of EA-ChebyKANConv-PICN.

\section{Definition of the EA-ChebyKANConv Layer}\label{sec:method}

\subsection{Tensor Input and Extraction of Local Neighbourhoods}

Let an input tensor $ X\in\R^{B\times C_{\mathrm{in}}\times H\times W},$ where $B$ denotes the batch size, $C_{\mathrm{in}}$ the number of input channels, and $H$ and $W$ the spatial dimensions. Consider a kernel of dimensions $K_h\times K_w$, a stride $(S_h,S_w)$ and a padding $(P_h,P_w)$. The spatial output dimensions are
\begin{align}
H_{\mathrm{out}}&=
\left\lfloor\frac{H+2P_h-K_h}{S_h}\right\rfloor+1,
\label{eq:cheby_hout}\\
W_{\mathrm{out}}&=
\left\lfloor\frac{W+2P_w-K_w}{S_w}\right\rfloor+1.
\label{eq:cheby_wout}
\end{align}
To lighten the notation, we set
\begin{equation}
P=C_{\mathrm{in}}K_hK_w,\qquad
L=H_{\mathrm{out}}W_{\mathrm{out}}.
\label{eq:cheby_PL}
\end{equation}
Thus, $P$ is the number of components of a flattened local neighbourhood, while $L$ is the number of spatial output positions.

The local extraction operation, which can be performed for example using \texttt{torch.nn.functional.unfold}, transforms the input into a tensor
\begin{equation}
U=\unfold(X)\in\R^{B\times P\times L}.
\label{eq:cheby_unfold}
\end{equation}
Each vector $U_{b,:,\,\ell}$ represents the local neighbourhood associated with example $b$ and spatial position $\ell$. The index $i$ jointly groups the input channel and the two spatial shifts of the kernel.

\subsection{Learnable Normalisation of the Components}

Chebyshev polynomials are evaluated here on $[-1,1]$. Each local component is therefore normalised using two learnable parameters: a shift $\mu_i$ and a scale $\theta_i$, for $i=1,\ldots,P$. These parameters are shared across the examples of the batch and the spatial positions. The specification studied defines the effective scale by
\begin{equation}
\widehat{\theta}_i=\max(\theta_i,\delta),
\qquad \delta=10^{-3}.
\label{eq:cheby_theta}
\end{equation}
The normalised variable is then
\begin{equation}
a_{b,i,\ell}
=\tanh\left(
\frac{U_{b,i,\ell}-\mu_i}{\widehat{\theta}_i}
\right).
\label{eq:cheby_normalization}
\end{equation}
The $\tanh$ function brings the values into the open interval $(-1,1)$ in exact arithmetic. To prevent numerical evaluations from reaching the endpoints of the interval, clipping is then applied:
\begin{equation}
z_{b,i,\ell}
=\clamp(a_{b,i,\ell},-1+\varepsilon,1-\varepsilon),
\qquad \varepsilon=10^{-5}.
\label{eq:cheby_clamp}
\end{equation}
This clipping is an additional numerical precaution. Chebyshev polynomials are defined at the points $-1$ and $1$; clipping is therefore not a mathematical condition for their definition. It may nevertheless be useful when the implementation uses the formula involving $\arccos$.

The parameters $\mu_i$ and $\theta_i$ are initialised to $0$ and $1$, respectively. It should be emphasised that the maximum in (\ref{eq:cheby_theta}) guarantees an effective scale at least equal to $\delta$, but does not directly constrain the trainable parameter $\theta_i$ to remain positive. Moreover, if $\theta_i<\delta$, the gradient of the effective scale with respect to $\theta_i$ is zero almost everywhere in this region. A smooth positive parameterisation, for example $\widehat{\theta}_i=\softplus(\rho_i)+\delta$, would constitute a different variant. It must not be silently substituted for the formulation actually used in the code.

\subsection{Construction of the Polynomial Basis}

We use Chebyshev polynomials of the first kind, defined by
\begin{equation}
T_k(z)=\cos(k\arccos z),\qquad k=0,\ldots,D,
\label{eq:cheby_definition}
\end{equation}
where $D$ denotes the maximal polynomial degree. They can also be constructed by recurrence:
\begin{align}
T_0(z)&=1,\label{eq:cheby_T0}\\
T_1(z)&=z,\label{eq:cheby_T1}\\
T_{k+1}(z)&=2zT_k(z)-T_{k-1}(z),\qquad k\geq1.
\label{eq:cheby_recurrence}
\end{align}
The recurrence provides an evaluation method that avoids the explicit computation of $\arccos$. The method retained in the final manuscript must correspond exactly to the one used in the program, notably to ensure the consistency of the gradients.

For each normalised component $z_{b,i,\ell}$, we construct the polynomial feature vector
\begin{equation}
\boldsymbol{\phi}(z_{b,i,\ell})
=
\begin{bmatrix}
T_0(z_{b,i,\ell})&
T_1(z_{b,i,\ell})&
\cdots&
T_D(z_{b,i,\ell})
\end{bmatrix}^{\mathsf T}.
\label{eq:cheby_feature_vector}
\end{equation}
Grouping these features for all examples, local components and spatial positions, we obtain the tensor
\begin{equation}
\Phi_{b,i,\ell,k}=T_k(z_{b,i,\ell}),
\qquad
\Phi\in\R^{B\times P\times L\times(D+1)}.
\label{eq:cheby_feature_tensor}
\end{equation}

\subsection{Aggregation of Contributions and Output Equation}

Let $ \mathcal{C}\in \R^{C_{\mathrm{out}}\times P\times(D+1)} $ be the tensor of trainable polynomial coefficients, where $C_{\mathrm{out}}$ denotes the number of output channels. For each output channel $o$, the response at position $\ell$ is obtained by summing the polynomial contributions of all components of the neighbourhood:
\begin{equation}
Y_{b,o,\ell}
=\sum_{i=1}^{P}\sum_{k=0}^{D}
\mathcal{C}_{o,i,k}\,T_k(z_{b,i,\ell}).
\label{eq:cheby_output_flat}
\end{equation}
The coefficients $\mathcal{C}_{o,i,k}$ are optimised during training in order to adapt the polynomial combination to the task considered. In compact form, the operation is written
\begin{equation}
Y=\operatorname{Contract}(\Phi,\mathcal{C}),
\end{equation}
where the contraction is over the dimensions corresponding to the local components and the polynomial degrees. A possible PyTorch implementation is
\begin{verbatim}
Y = torch.einsum("bild,oid->bol", x_cheby, cheby_coeffs)
\end{verbatim}
where \texttt{x\_cheby} represents $\Phi$ and \texttt{cheby\_coeffs} represents $\mathcal{C}$. The flattened result belongs to $\R^{B\times C_{\mathrm{out}}\times L}$. It is then reshaped to obtain
\begin{equation}
Y_{\mathrm{spatial}}\in
\R^{B\times C_{\mathrm{out}}\times H_{\mathrm{out}}\times W_{\mathrm{out}}}.
\label{eq:cheby_output_spatial}
\end{equation}
In the configuration considered, no additional bias and no additional activation function is applied after this aggregation.

\subsection{Initialisation and Number of Parameters}

The normalisation parameters are initialised by
\begin{equation}
\mu_i=0,\qquad \theta_i=1,\qquad i=1,\ldots,P.
\label{eq:cheby_init_norm}
\end{equation}
The polynomial coefficients are initialised according to a centred normal distribution, with a standard deviation
\begin{equation}
\sigma_{\mathcal{C}}=\frac{1}{P(D+1)},\qquad
\mathcal{C}_{o,i,k}\sim
\mathcal{N}(0,\sigma_{\mathcal{C}}^2).
\label{eq:cheby_init_coeff}
\end{equation}
This expression describes the initialisation of the specification considered; it does not constitute a guarantee of optimality for all configurations.

The number of trainable polynomial coefficients is $N_{\mathcal{C}}=C_{\mathrm{out}}P(D+1)$ The normalisation parameters comprise $P$ shifts and $P$ scales, i.e. $ N_{\mathrm{norm}}=2P $ The total number of trainable parameters of the layer is therefore
\begin{align}
N_{\mathrm{param}}
&=N_{\mathcal{C}}+N_{\mathrm{norm}}\nonumber\\
&=C_{\mathrm{out}}P(D+1)+2P\nonumber\\
&=P\left[C_{\mathrm{out}}(D+1)+2\right].
\label{eq:cheby_num_params}
\end{align}
This count assumes that the vector of polynomial degrees is fixed and stored as a buffer, and that no bias is used. By way of comparison, a standard convolution without bias has $C_{\mathrm{out}}P$ parameters. The proposed layer therefore has more parameters than a standard convolution without bias for every degree $D\geq0$, under this parameterisation. It would consequently be incorrect to describe it a priori as more compact on the sole basis of the number of parameters. Any possible parameter efficiency must be evaluated at the level of the complete architecture and at comparable performance.

\clearpage
\section{Diagrams of the Proposed Layer}\label{sec:diagrams}

\begin{figure}[H]
\centering
\textbf{(a) General functional view}
\par\medskip
\begin{tikzpicture}[
  node distance=5mm and 5mm,
  block/.style={draw=opdraw,fill=opfill,rounded corners=2mm,thick,align=center,text width=2.45cm,minimum height=1.1cm,inner sep=4pt},
  io/.style={draw=iodraw,fill=iofill,rounded corners=2mm,thick,align=center,text width=2.45cm,minimum height=1.1cm,inner sep=4pt},
  poly/.style={draw=polydraw,fill=polyfill,rounded corners=2mm,thick,align=center,text width=2.55cm,minimum height=1.1cm,inner sep=4pt},
  agg/.style={draw=aggdraw,fill=aggfill,rounded corners=2mm,thick,align=center,text width=2.55cm,minimum height=1.1cm,inner sep=4pt},
  output/.style={draw=iodraw,fill=iofill,rounded corners=2mm,thick,align=center,text width=2.45cm,minimum height=1.1cm,inner sep=4pt},
  arrow/.style={-{Stealth[length=2.2mm]},thick,draw=iodraw},
  smalllabel/.style={font=\scriptsize,align=center,text=groupdraw}
]
\node[io] (x) {\textbf{Input 2D}\\$X\in\R^{B\times C_{\rm in}\times H\times W}$};
\node[block,right=of x] (u) {\textbf{Local extraction}\\$U=\unfold(X)$\\$B\times P\times L$};
\node[block,right=of u] (z) {\textbf{Normalisation}\\$\tanh((U-\mu)/\widehat{\theta})$\\Numerical clipping};
\node[poly,below=10mm of z] (phi) {\textbf{Chebyshev basis}\\$\Phi_{b,i,\ell,k}=T_k(z_{b,i,\ell})$\\$k=0,\ldots,D$};
\node[agg,left=of phi] (sum) {\textbf{Learned combination}\\$\displaystyle\sum_{i=1}^{P}\sum_{k=0}^{D}\mathcal C_{o,i,k}\Phi_{b,i,\ell,k}$};
\node[output,left=of sum] (y) {\textbf{Reshaping}\\$\widetilde Y\longrightarrow Y$\\Spatial output};
\draw[arrow] (x)--(u);
\draw[arrow] (u)--(z);
\draw[arrow] (z)--node[right,smalllabel,xshift=1mm]{$z\in(-1,1)$}(phi);
\draw[arrow] (phi)--(sum);
\draw[arrow] (sum)--(y);
\node[draw=groupdraw,dashed,rounded corners=2mm,thick,fit=(z)(phi),inner sep=3mm,
label={[smalllabel]above:Feature construction}] {};
\end{tikzpicture}

\par\medskip
\textbf{(b) Detail of the operations}
\par\medskip
\begin{tikzpicture}[
  node distance=6mm,
  tensor/.style={rectangle,rounded corners=2mm,draw=iodraw,fill=iofill,thick,minimum width=8.2cm,minimum height=9mm,align=center},
  extract/.style={rectangle,rounded corners=2mm,draw=opdraw,fill=opfill,thick,minimum width=8.2cm,minimum height=11mm,align=center},
  normstyle/.style={rectangle,rounded corners=2mm,draw=opdraw,fill=opfill,thick,minimum width=8.2cm,minimum height=11mm,align=center},
  chebystyle/.style={rectangle,rounded corners=2mm,draw=polydraw,fill=polyfill,thick,minimum width=8.2cm,minimum height=11mm,align=center},
  aggstyle/.style={rectangle,rounded corners=2mm,draw=aggdraw,fill=aggfill,thick,minimum width=8.2cm,minimum height=11mm,align=center}
]
\node[tensor] (input) {\textbf{Spatial input}\\$\mathbf X\in\R^{C_{\mathrm{in}}\times H\times W}$};
\node[extract,below=of input] (unfold) {\textbf{Geometric extraction (\texttt{unfold})}\\Splitting into local patches $\mathbf x\in\R^P$};
\node[normstyle,below=of unfold] (norm) {\textbf{Learnable normalisation}\\$\displaystyle z_i=\clamp\!\left[\tanh\!\left(\frac{x_i-\mu_i}{\max(\theta_i,10^{-3})}\right),-1+10^{-5},1-10^{-5}\right]$};
\node[chebystyle,below=of norm] (cheby) {\textbf{Evaluation of the polynomial basis}\\$\displaystyle \big(T_0(z_i),T_1(z_i),\ldots,T_D(z_i)\big)$};
\node[aggstyle,below=of cheby] (einsum) {\textbf{Learnable tensor aggregation}\\$\displaystyle y_o=\sum_{i=1}^{P}\sum_{k=0}^{D}\mathcal C_{o,i,k}T_k(z_i)$};
\node[tensor,below=of einsum] (output) {\textbf{Spatial output}\\$\mathbf Y\in\R^{C_{\mathrm{out}}\times H_{\mathrm{out}}\times W_{\mathrm{out}}}$};
\draw[-{Stealth},thick,draw=iodraw] (input)--(unfold);
\draw[-{Stealth},thick,draw=iodraw] (unfold)--(norm);
\draw[-{Stealth},thick,draw=iodraw] (norm)--(cheby);
\draw[-{Stealth},thick,draw=iodraw] (cheby)--(einsum);
\draw[-{Stealth},thick,draw=iodraw] (einsum)--(output);
\end{tikzpicture}
\caption{Complementary representations of the Conv-ChebyshevKAN convolutional layer: (a) general functional view; (b) detail of the operations and of the learnable normalisation.}
\label{fig:chebykan}
\end{figure}
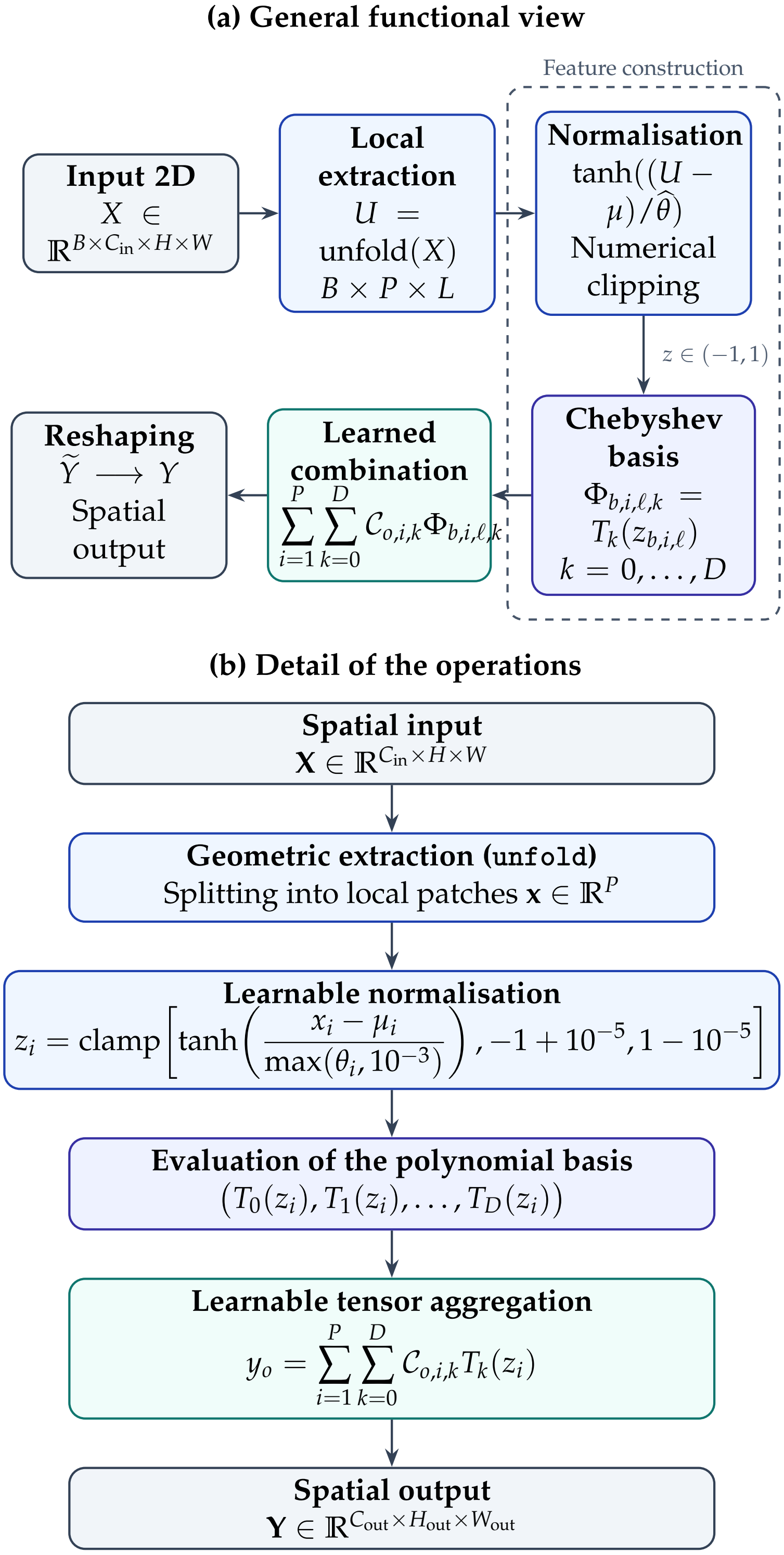

Figure~\ref{fig:chebykan} presents two complementary representations of Conv-ChebyshevKAN. The first summarises the flow of computation from the spatial input to the reconstruction of the output; the second details the local normalisation, the construction of the Chebyshev basis and the tensor aggregation. The parameters $\mu$, $\theta$ and $\mathcal{C}$ are optimised jointly by backpropagation. The expressions appearing in the diagrams are aligned with the mathematical formulation retained in equations (\ref{eq:cheby_theta})--(\ref{eq:cheby_output_flat}).

\section{Mathematical Analysis and Complexity}\label{sec:analysis}

\subsection{Additive Structure of a Single Layer}

For an output channel $o$ and a spatial position $\ell$, equation (\ref{eq:cheby_output_flat}) can be rewritten in the form
\begin{equation}
Y_{b,o,\ell}=\sum_{i=1}^{P}g_{o,i}(U_{b,i,\ell}),
\end{equation}
where
\begin{equation}
g_{o,i}(u)=\sum_{k=0}^{D}\mathcal C_{o,i,k}
T_k\!\left(
\clamp\!\left[
\tanh\!\left(\frac{u-\mu_i}{\max(\theta_i,\delta)}\right),
-1+\varepsilon,1-\varepsilon
\right]\right).
\end{equation}
The local transformation of a single layer is therefore additive with respect to the components of the patch. This observation is important for correctly characterising the representation capacity of the layer. Each coordinate contributes to the result through a univariate function, then the contributions are added. In this expression taken in isolation, there is no explicit product term between two distinct coordinates of the patch, such as $U_iU_j$ for $i\neq j$. Interactions between features may nevertheless appear after the composition of several layers and intermediate nonlinear transformations.

\begin{proposition}
For a single Conv-ChebyshevKAN layer as defined by (\ref{eq:cheby_output_flat}), the mixed derivative with respect to two distinct coordinates of the patch is zero at points where the derivatives considered exist:
\[
\frac{\partial^2Y_{b,o,\ell}}
{\partial U_{b,i,\ell}\,\partial U_{b,j,\ell}}=0,
\qquad i\neq j.
\]
\end{proposition}
\begin{proof}
The output is a sum of univariate functions, each depending on a single coordinate $U_{b,i,\ell}$. Differentiation with respect to $U_{b,i,\ell}$ eliminates all terms that do not depend on this coordinate and leaves a function of $U_{b,i,\ell}$ only. Its derivative with respect to another coordinate $U_{b,j,\ell}$ is therefore zero when $i\neq j$ and when the derivatives exist.
\end{proof}

\subsection{Redundancy of the Degree-Zero Coefficients}

Since $T_0(z)=1$, the output equation contains
\begin{equation}
\sum_{i=1}^{P}\mathcal C_{o,i,0}T_0(z_{b,i,\ell})
=\sum_{i=1}^{P}\mathcal C_{o,i,0}.
\end{equation}
This contribution is constant with respect to the input, the example and the spatial position. For each output channel $o$, the $P$ coefficients $\mathcal C_{o,i,0}$ therefore enter only through their sum. They are not all individually identifiable from the function realised by the layer.

\begin{proposition}
For each output channel $o$, any change $\Delta_{o,i,0}$ satisfying
$\sum_{i=1}^{P}\Delta_{o,i,0}=0$ leaves unchanged the function represented by the layer.
\end{proposition}
\begin{proof}
The variation of the output associated with the degree-zero coefficients is
$\sum_i\Delta_{o,i,0}T_0(z_{b,i,\ell})=\sum_i\Delta_{o,i,0}=0$.
All other terms remain unchanged.
\end{proof}
This redundancy represents $P-1$ non-identifiable degrees of freedom per output channel when $P\geq2$. It does not change the number of parameters stored by the implementation, but it must be taken into account in the interpretation of the parameterisation. A possible reformulation could share a single constant bias per output channel and remove the redundant constant coefficients. Such a modification would, however, define a variant of the layer and should be presented as such.

\subsection{Number of Parameters}

The total number of trainable parameters is given by:
\begin{equation}
N_{\mathrm{param}}=C_{\mathrm{out}}P(D+1)+2P,
\qquad P=C_{\mathrm{in}}K_hK_w.
\label{eq:paramcount_analysis}
\end{equation}
It grows linearly with the number of output channels, the size of the neighbourhood and the number of polynomial degrees. The dependence on $D$ is an essential element of the trade-off between richness of the representation, memory cost and computational cost. It is therefore necessary to report the degree used in each experiment, and not only the number of layers.

\subsection{Computational Complexity}

Patch extraction (unfold) produces a tensor of size $B \times P \times L$ and therefore has a cost proportional to $BPL$. The evaluation of the Chebyshev polynomials $T_k(z_{b,i,\ell})$ for all components and positions, via the trigonometric formula (the implementation evaluates $\cos(k\arccos z)$), requires a number of operations of order $\mathcal{O}(BPLD)$. Finally, the contraction of the polynomial evaluations with the trainable coefficients requires a dominant cost of order,
\begin{equation}
\mathcal O\!\left(B\,C_{\mathrm{out}}\,P\,L\,(D+1)\right).
\end{equation}
This expression describes the dominant asymptotic cost of the tensor contraction, without including the constants linked to the implementation, memory access, numerical precision or hardware optimisations. Comparisons of execution time must therefore be carried out on identical hardware, with equal tensor dimensions and according to an explicit measurement protocol.

\subsection{Boundedness of the Basis and Gradient Behaviour}

\begin{proposition}
\label{prop:chebyshev_bound_deriv}
Let $T_k$ be the Chebyshev polynomial of the first kind of integer degree $k \ge 1$. On the interval $[-1,1]$, it satisfies the amplitude bound:
\begin{equation}
|T_k(z)| \le 1, \qquad \forall z \in [-1,1],
\label{eq:cheb_amp_bound}
\end{equation}
as well as the exact equality for the maximum of its first derivative:
\begin{equation}
\max_{z \in [-1,1]} |T_k'(z)| = k^2.
\label{eq:cheb_deriv_max}
\end{equation}
\end{proposition}

\begin{proof}
For all $z \in [-1,1]$, set $z = \cos\theta$ with $\theta \in [0,\pi]$. By definition of the Chebyshev polynomials of the first kind, we have:
\begin{equation*}
T_k(\cos\theta) = \cos(k\theta).
\end{equation*}
Since $\theta \in [0,\pi]$ and $k \ge 1$, the angle $k\theta$ is real and $|\cos(k\theta)| \le 1$, which establishes \eqref{eq:cheb_amp_bound}.

Consider now $z \in (-1,1)$, so that $\theta \in (0,\pi)$ and $\sin\theta > 0$. Differentiating the equality $T_k(\cos\theta) = \cos(k\theta)$ with respect to $\theta$, the chain rule gives:
\begin{equation*}
-\sin\theta\, T_k'(\cos\theta) = -k\sin(k\theta),
\end{equation*}
whence:
\begin{equation}
T_k'(z) = k\,\frac{\sin(k\theta)}{\sin\theta}, \qquad \forall z = \cos\theta \in (-1,1).
\label{eq:cheb_deriv_expr}
\end{equation}

Let us establish by induction on $k \ge 1$ that, for all $\theta \in (0,\pi)$,
\begin{equation}
|\sin(k\theta)| \le k\sin\theta.
\label{eq:sin_recurrence}
\end{equation}
For $k = 1$, the inequality $|\sin\theta| \le \sin\theta$ is immediate since $\sin\theta > 0$. Suppose \eqref{eq:sin_recurrence} holds at rank $k \ge 1$. By trigonometric expansion and the triangle inequality, we have:
\begin{align*}
\big|\sin\big((k+1)\theta\big)\big|
&= \big|\sin(k\theta)\cos\theta + \cos(k\theta)\sin\theta\big| \\
&\le |\sin(k\theta)|\,|\cos\theta| + |\cos(k\theta)|\,\sin\theta \\
&\le (k\sin\theta)\cdot 1 + 1\cdot\sin\theta = (k+1)\sin\theta,
\end{align*}
since $|\cos\theta| \le 1$ and $|\cos(k\theta)| \le 1$. The induction is thus established.

Substituting \eqref{eq:sin_recurrence} into \eqref{eq:cheb_deriv_expr} and dividing by $\sin\theta > 0$, we obtain:
\begin{equation*}
|T_k'(z)| = k\,\frac{|\sin(k\theta)|}{\sin\theta} \le k^2, \qquad \forall z \in (-1,1).
\end{equation*}
Since $T_k'$ is continuous on the compact segment $[-1,1]$, it follows that $\max_{z \in [-1,1]} |T_k'(z)| \le k^2$.

Finally, when $z \to 1^-$ (i.e. $\theta \to 0^+$), the equivalents $\sin(k\theta) \sim k\theta$ and $\sin\theta \sim \theta$ give $\frac{\sin(k\theta)}{\sin\theta} \to k$, whence $T_k'(1) = k^2$. By parity of $T_k$ (since $T_k(-z) = (-1)^k T_k(z)$ and therefore $|T_k'(-z)| = |T_k'(z)|$), we also have $|T_k'(-1)| = k^2$. This bound is therefore attained on $[-1,1]$, which establishes \eqref{eq:cheb_deriv_max}.
\end{proof}

On $[-1,1]$, the Chebyshev polynomials of integer degree $k \ge 1$ satisfy \eqref{eq:cheb_amp_bound}, namely $|T_k(z)| \le 1$. While this property does effectively limit the amplitude of the polynomial features, it is not sufficient to conclude that training is globally stable. Indeed, according to Proposition~\ref{prop:chebyshev_bound_deriv} and equality \eqref{eq:cheb_deriv_max}, the maximal derivative of $T_k$ on $[-1,1]$ is $k^2$ and therefore grows like $k^2$. High degrees can thus amplify certain local derivatives, even when the values of the polynomials remain bounded.

Clipping in (\ref{eq:cheby_clamp}) also introduces regions where the derivative of the clipping function is zero. When $a_{b,i,\ell}$ exceeds one of the authorised bounds, the gradient transmitted through this operation is zero for this component. The $\tanh$ function can also exhibit saturation when its argument is of large amplitude. These phenomena must be studied empirically, for example by recording the proportion of clipped activations, the distribution of the parameters $\theta_i$ and the norms of the gradients during training.

\subsection{Theoretical Orthogonality and Empirical Distribution}

The orthogonality given by~\eqref{eq:orthogonality} is defined with respect to the measure $\mathrm{d}\mu(x) = \frac{\mathrm{d}x}{\sqrt{1-x^2}}$ on $(-1,1)$~\cite{mason2002,sidharth2024}. In contrast, the values $z_{b,i,\ell}$ arising from the images and the learnable normalisation follow an empirical distribution that depends on the data, the parameters and the training. It is therefore not justified to assume that the features $T_k(z)$ remain orthogonal under this empirical distribution. A complementary analysis could estimate the empirical Gram matrix of the features, for example over a set of $N$ evaluations (such as the set of elements $z_{b,i,\ell}$ of a batch):
\begin{equation}
G_{kq} = \frac{1}{N}\sum_{n=1}^{N} T_k(z_n)\,T_q(z_n), \qquad 0 \le k,q \le D,
\label{eq:gram_empirique}
\end{equation}
and compare it with the diagonal structure expected under a weighting or sampling consistent with the Chebyshev measure. This analysis would make it possible to distinguish the mathematical orthogonality of the basis from the correlation actually observed in the activations of the network.

\section{Implementation and Reproducibility}

\subsection{Initialisation}

The initialisation of the normalisation parameters is given by $\mu_i=0$ and $\theta_i=1$. The polynomial coefficients are initialised according to the normal distribution in (\ref{eq:cheby_init_coeff}). To ensure reproducibility, it is necessary to specify the random seed, the numerical precision, the PyTorch version, the method used to evaluate the polynomials and the exact dimensions of each layer.

\subsection{Computation of the Basis}

The trigonometric formula $T_k(z)=\cos(k\arccos z)$ and the recurrence (\ref{eq:cheby_recurrence}) define mathematically the same family. They may, however, produce different numerical behaviours and computation graphs in finite precision. The implementation used here evaluates the polynomials by the trigonometric formula, via $\arccos$; the recurrence is an alternative that was not used. It is recommended to compare the values and gradients produced by the two methods in double precision on a set of points in $[-1+\varepsilon,1-\varepsilon]$.

\subsection{Implementation Variants to Distinguish}

Direct normalisation by $\max(\theta_i,\delta)$ must not be confused with a positive scale parameterised by $\softplus(\rho_i)+\delta$. Likewise, an evaluation by the trigonometric formula must not be described as a recursive evaluation if the code does not use the latter. Finally, adding a bias, a post-convolutional activation or batch normalisation would modify the definition of the layer presented here. Each variant must be documented separately and the equations of the manuscript must correspond to the version actually evaluated.

\section{Experimental Protocol on Fashion-MNIST and EuroSAT}\label{sec:experiments}

\subsection{Experimental Question}

The experimental objective is to determine whether replacing certain classical convolutions by Conv-ChebyshevKAN modifies classification performance and computational cost in a controlled setting. The hypotheses to examine are as follows: (H1) the polynomial layer can reach an accuracy and a macro-F1 score comparable to those of a classical convolution; (H2) the polynomial degree is associated with differences in performance, the number of parameters and the execution cost across the configurations studied (no isolated degree sweep was performed); (H3) the effects of the learnable normalisation and of the degree are explored across configurations, but no normalisation or degree ablation was performed; (H4) the integration of Chebyshev polynomial functions into the convolutional layers is associated with the classification performance observed on satellite images, but no spectral or feature analysis is presented. These hypotheses are experimental questions and not established results.

\subsection{Datasets and Splits}

Fashion-MNIST contains 60\,000 training images and 10\,000 test images, in greyscale, of size $28\times28$, divided into ten classes \citep{xiao2017}. A stratified validation split of 5\,000 images can be extracted exclusively from the training set; the remaining 55\,000 images are then used to fit the parameters. The test set must be consulted only after the selection of the hyperparameters and of the stopping point. The image normalisation statistics must be computed only on the training part.

The EuroSAT dataset~\cite{eurosat2019} comprises ten land-cover classes: AnnualCrop, Forest, HerbaceousVegetation, Highway, Industrial, Pasture, PermanentCrop, Residential, River and SeaLake. It consists of colour satellite images, of dimensions $64\times64$ pixels and with three channels (RGB). For the PureDenseChebyKAN run, the images were resized to $32\times32$ with ImageNet normalisation (mean $[0.485, 0.456, 0.406]$, standard deviation $[0.229, 0.224, 0.225]$), loaded via \texttt{torchvision.datasets.EuroSAT} (downloaded, not from the Hugging Face cache), and split by an 80/20 random split with generator seed 42 --- 21\,600 images for training and 5\,400 for validation, with no test set; the reported PureDenseChebyKAN metrics are validation metrics (macro-averaged precision, recall and F1), obtained after 15 epochs with batch size 64, AdamW (learning rate $3\times10^{-4}$, weight decay $10^{-4}$), ReduceLROnPlateau (factor 0.5, patience 2), gradient clipping (max norm 1.0) and cross-entropy loss. The model initialisation itself was not seeded. For the EA-ChebyKANConv and CNNNet runs, the images were used at $64\times64$ with no resizing, loaded from the Hugging Face dataset \texttt{giswqs/EuroSAT\_RGB}; only the Hugging Face train split (18\,900 images) was used, re-split by a stratified 70/15/15 split with seed 42 --- 13\,230 images for training, 2\,835 for validation and 2\,835 for testing (the Hugging Face validation and test splits were not used); training used augmentation (horizontal and vertical flips, rotation by $90^\circ$), normalisation with mean and standard deviation $0.5$, batch size 32, 15 epochs, Adam (learning rate $10^{-3}$, weight decay $10^{-4}$), ReduceLROnPlateau (factor 0.5, patience 2) and the best checkpoint by validation loss; the reported metrics are test metrics on the 2\,835-image re-split test set. The dataset version and access date are not recorded. PureDenseChebyKAN was run on $32\times32$ resized inputs (confirmed by the supplied code), so its deficit relative to the other two models is confounded with input resolution, evaluation split (validation versus test) and data source (torchvision versus Hugging Face); the comparison must be equalised before it can be interpreted.

\subsubsection{Experimental Setting}
\label{subsubsec:cadre_experimental}

In this section, we study the training and performance of several convolutional KAN architectures against a classical convolutional network~\cite{bodner2024} and ChebyKAN \cite{sidharth2024}, also integrating our model \texttt{EA-ChebyKANConv}. We conduct this study on the Fashion-MNIST~\cite{xiao2017} and EuroSAT~\cite{eurosat2019} datasets, chosen for the richness of their structures and the complexity of their visual features, in order to carry out hyperparameter optimisation, training and evaluation of \texttt{EA-ChebyKANConv} as well as of the reference architectures.

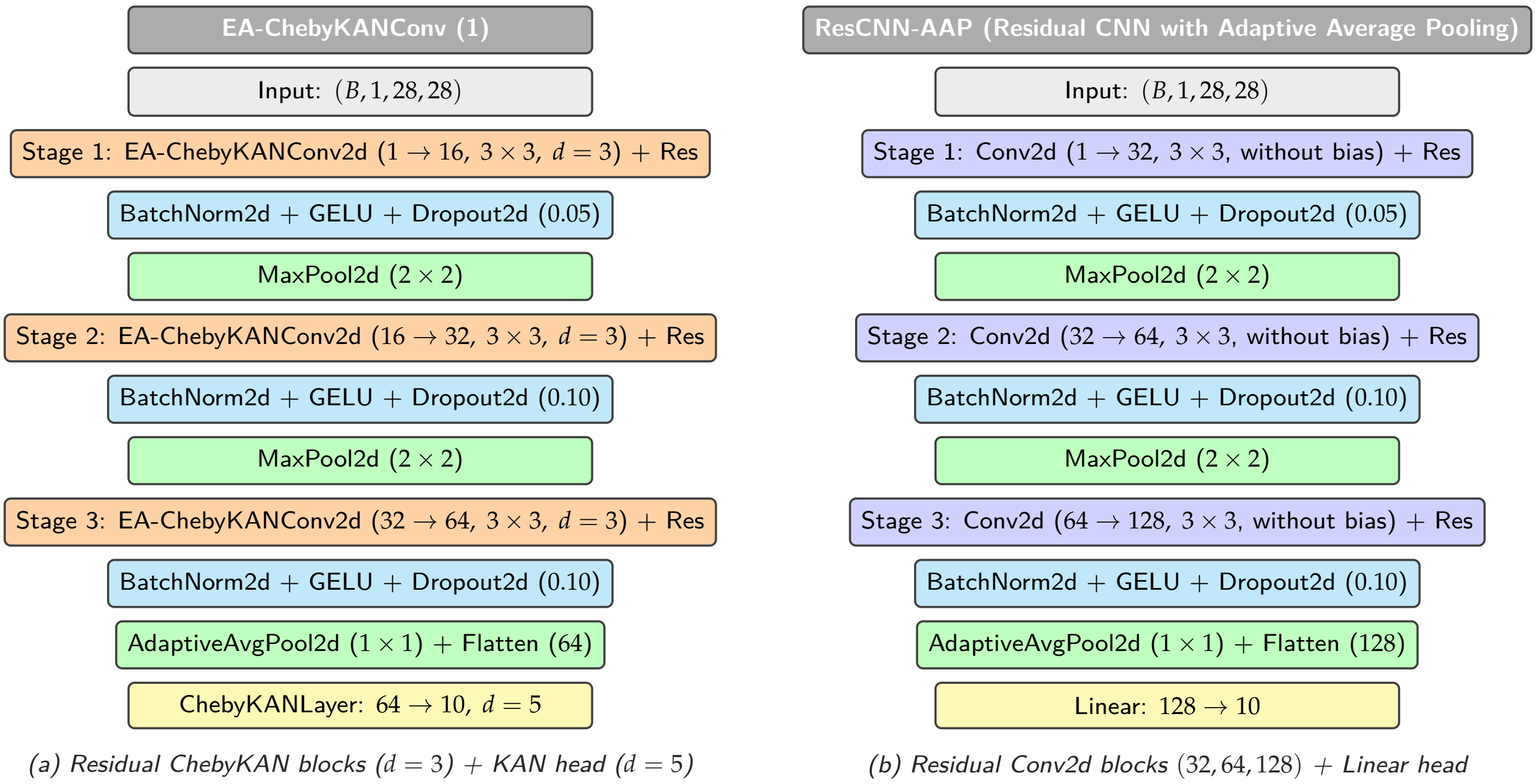
\begin{figure*}[htbp]
\centering
\begin{tikzpicture}[
    node distance=0.14cm,
    box/.style={
        rectangle,
        rounded corners=2pt,
        draw=black!75,
        line width=0.7pt,
        minimum width=5.3cm,
        minimum height=0.52cm,
        align=center,
        font=\sffamily\scriptsize
    },
    headerbox/.style={box, fill=gray!65, text=white, font=\sffamily\bfseries\scriptsize},
    inputbox/.style={box, fill=gray!15},
    kanconvbox/.style={box, fill=orange!35},
    cnnbox/.style={box, fill=blue!18},
    normactbox/.style={box, fill=cyan!22},
    poolbox/.style={box, fill=green!25},
    headbox/.style={box, fill=yellow!35},
    subcap/.style={
        rectangle,
        draw=none,
        fill=none,
        minimum width=5.3cm,
        align=center,
        font=\sffamily\scriptsize\itshape,
        text=black!85
    }
]

\node[headerbox] (h_kan) {EA-ChebyKANConv (1) };
\node[inputbox, below=of h_kan] (in_kan) {Input: $(B, 1, 28, 28)$};

\node[kanconvbox, below=of in_kan] (s1_kan) {Stage 1: EA-ChebyKANConv2d ($1 \to 16,\; 3\times 3,\; d=3$) + Res};
\node[normactbox, below=of s1_kan] (na1_kan) {BatchNorm2d + GELU + Dropout2d ($0.05$)};
\node[poolbox, below=of na1_kan] (p1_kan) {MaxPool2d ($2\times 2$)};

\node[kanconvbox, below=of p1_kan] (s2_kan) {Stage 2: EA-ChebyKANConv2d ($16 \to 32,\; 3\times 3,\; d=3$) + Res};
\node[normactbox, below=of s2_kan] (na2_kan) {BatchNorm2d + GELU + Dropout2d ($0.10$)};
\node[poolbox, below=of na2_kan] (p2_kan) {MaxPool2d ($2\times 2$)};

\node[kanconvbox, below=of p2_kan] (s3_kan) {Stage 3: EA-ChebyKANConv2d ($32 \to 64,\; 3\times 3,\; d=3$) + Res};
\node[normactbox, below=of s3_kan] (na3_kan) {BatchNorm2d + GELU + Dropout2d ($0.10$)};
\node[poolbox, below=of na3_kan] (gap_kan) {AdaptiveAvgPool2d ($1\times 1$) + Flatten ($64$)};

\node[headbox, below=of gap_kan] (fc_kan) {ChebyKANLayer: $64 \to 10,\; d=5$};
\node[subcap, below=of fc_kan] (sc_kan) {(a) Residual ChebyKAN blocks ($d=3$) + KAN head ($d=5$)};

\node[headerbox, right=2.39cm of h_kan] (h_cnn) {ResCNN-AAP (Residual CNN with Adaptive Average Pooling)};
\node[inputbox, below=of h_cnn] (in_cnn) {Input: $(B, 1, 28, 28)$};

\node[cnnbox, below=of in_cnn] (s1_cnn) {Stage 1: Conv2d ($1 \to 32,\; 3\times 3$, without bias) + Res};
\node[normactbox, below=of s1_cnn] (na1_cnn) {BatchNorm2d + GELU + Dropout2d ($0.05$)};
\node[poolbox, below=of na1_cnn] (p1_cnn) {MaxPool2d ($2\times 2$)};

\node[cnnbox, below=of p1_cnn] (s2_cnn) {Stage 2: Conv2d ($32 \to 64,\; 3\times 3$, without bias) + Res};
\node[normactbox, below=of s2_cnn] (na2_cnn) {BatchNorm2d + GELU + Dropout2d ($0.10$)};
\node[poolbox, below=of na2_cnn] (p2_cnn) {MaxPool2d ($2\times 2$)};

\node[cnnbox, below=of p2_cnn] (s3_cnn) {Stage 3: Conv2d ($64 \to 128,\; 3\times 3$, without bias) + Res};
\node[normactbox, below=of s3_cnn] (na3_cnn) {BatchNorm2d + GELU + Dropout2d ($0.10$)};
\node[poolbox, below=of na3_cnn] (gap_cnn) {AdaptiveAvgPool2d ($1\times 1$) + Flatten ($128$)};

\node[headbox, below=of gap_cnn] (fc_cnn) {Linear: $128 \to 10$};
\node[subcap, below=of fc_cnn] (sc_cnn) {(b) Residual Conv2d blocks $(32,64,128)$ + Linear head};

\end{tikzpicture}
\caption{Side-by-side comparison of the two architectures of this script on Fashion-MNIST (without arrows between layers, 15 epochs, \texttt{batch\_size=128}, \texttt{lr=2e-3}, \texttt{AdamW} + \texttt{CosineAnnealingLR}, \texttt{label\_smoothing=0.05}): \textbf{(a) EA-ChebyKANConv (1)}, composed of three residual \texttt{ChebyKANBlock} layers with \texttt{EA-ChebyKANConv2d} ($3\times 3$, degree $d=3$, channels $(16,32,64)$), \texttt{BatchNorm2d}, \texttt{GELU}, \texttt{Dropout2d} and a \texttt{ChebyKANLayer} head ($64 \to 10$, degree $d=5$); \textbf{(b) ResCNN-AAP}, a classical residual convolutional architecture with three \texttt{CNNBlock} blocks (\texttt{Conv2d} $3\times 3$ without bias, channels $(32,64,128)$) with \texttt{BatchNorm2d}, \texttt{GELU}, \texttt{Dropout2d} and a \texttt{Linear} head ($128 \to 10$). [lr=2e-3 lies outside the learning-rate grid in Table~\ref{tab:hyperparams_values}.]}
\label{fig:chebykannet_vs_baselinecnn_wide_gap}
\end{figure*}

We thus compare architectures combining fully connected layers (MLP), KAN layers, spline-based KAN convolutions~\cite{bodner2024}, classical convolutions and our \texttt{EA-ChebyKANConv} approach based on Chebyshev polynomials~\cite{mason2002,sidharth2024}.
We proposed architectures combining residual KAN convolutional layers, classical convolutional layers and dense KAN layers. Figures~\ref{fig:chebykannet_vs_baselinecnn_wide_gap}, ~\ref{fig:all_three_models_comparison}, ~\ref{fig:mnist_chebykan_boosted} below present the architectures evaluated on Fashion-MNIST. Several models are used here, combining our EA-ChebyKANConv model with other CNN architectures.

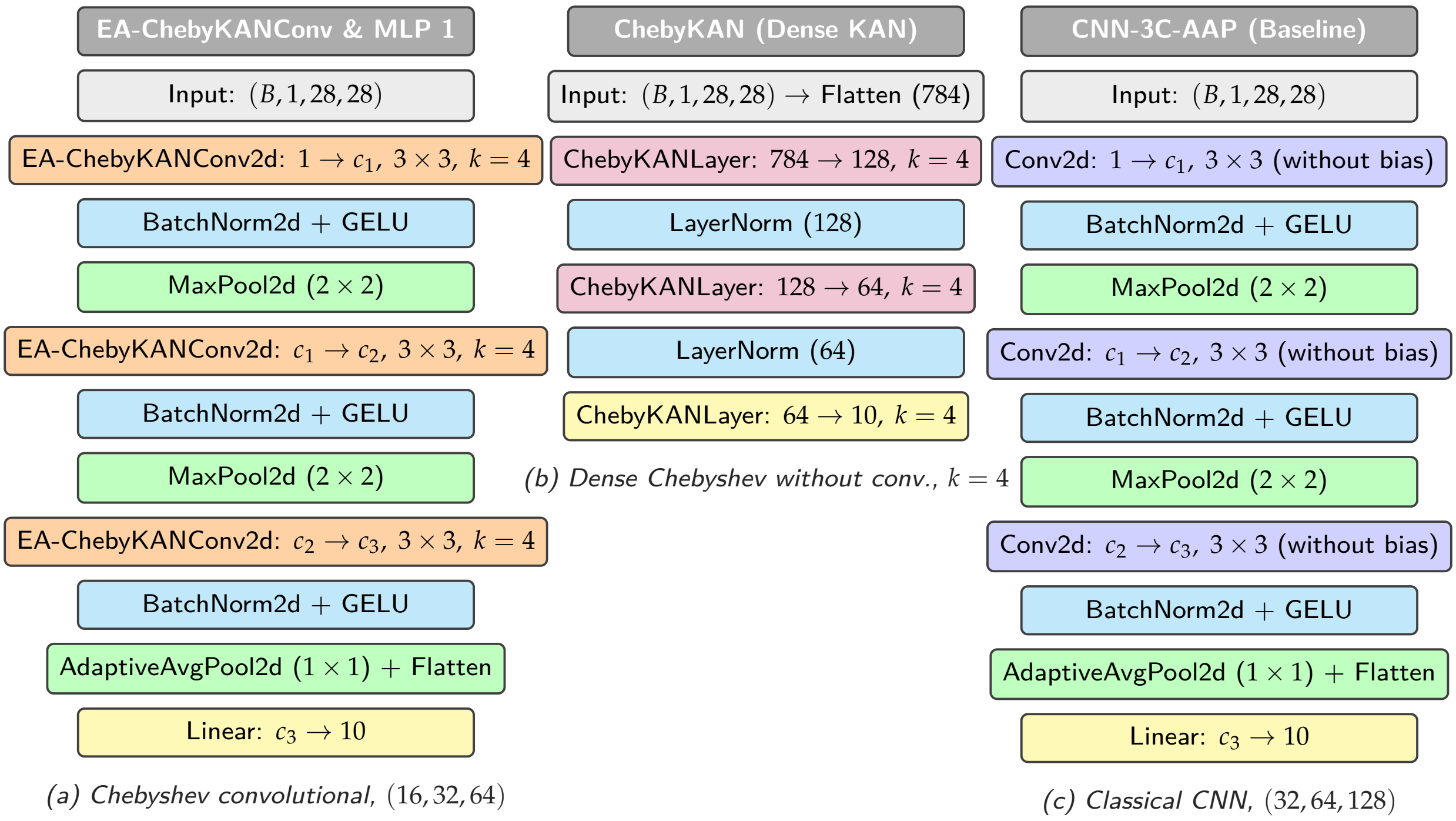
\begin{figure*}[htbp]
\centering
\resizebox{\textwidth}{!}{%
\begin{tikzpicture}[
    node distance=0.14cm,
    box/.style={
        rectangle,
        rounded corners=2pt,
        draw=black!75,
        line width=0.7pt,
        minimum width=4.3cm,
        minimum height=0.52cm,
        align=center,
        font=\sffamily\scriptsize
    },
    headerbox/.style={box, fill=gray!65, text=white, font=\sffamily\bfseries\scriptsize},
    inputbox/.style={box, fill=gray!15},
    kanconvbox/.style={box, fill=orange!35},
    mlpkanbox/.style={box, fill=purple!22},
    cnnbox/.style={box, fill=blue!18},
    normactbox/.style={box, fill=cyan!22},
    poolbox/.style={box, fill=green!25},
    headbox/.style={box, fill=yellow!35},
    subcap/.style={
        rectangle,
        draw=none,
        fill=none,
        minimum width=4.3cm,
        align=center,
        font=\sffamily\scriptsize\itshape,
        text=black!85
    }
]

\node[headerbox] (h_kan) {EA-ChebyKANConv \& MLP 1};
\node[inputbox, below=of h_kan] (in_kan) {Input: $(B, 1, 28, 28)$};

\node[kanconvbox, below=of in_kan] (c1_kan) {EA-ChebyKANConv2d: $1 \to c_1,\; 3\times 3,\; k=4$};
\node[normactbox, below=of c1_kan] (na1_kan) {BatchNorm2d + GELU};
\node[poolbox, below=of na1_kan] (p1_kan) {MaxPool2d ($2\times 2$)};

\node[kanconvbox, below=of p1_kan] (c2_kan) {EA-ChebyKANConv2d: $c_1 \to c_2,\; 3\times 3,\; k=4$};
\node[normactbox, below=of c2_kan] (na2_kan) {BatchNorm2d + GELU};
\node[poolbox, below=of na2_kan] (p2_kan) {MaxPool2d ($2\times 2$)};

\node[kanconvbox, below=of p2_kan] (c3_kan) {EA-ChebyKANConv2d: $c_2 \to c_3,\; 3\times 3,\; k=4$};
\node[normactbox, below=of c3_kan] (na3_kan) {BatchNorm2d + GELU};
\node[poolbox, below=of na3_kan] (gap_kan) {AdaptiveAvgPool2d ($1\times 1$) + Flatten};

\node[headbox, below=of gap_kan] (fc_kan) {Linear: $c_3 \to 10$};
\node[subcap, below=of fc_kan] (sc_kan) {(a) Chebyshev convolutional, $(16,32,64)$};

\node[headerbox, right=1cm of h_kan] (h_mlp) {ChebyKAN (Dense KAN)};
\node[inputbox, below=of h_mlp] (in_mlp) {Input: $(B, 1, 28, 28) \to$ Flatten ($784$)};
\node[mlpkanbox, below=of in_mlp] (l1_mlp) {ChebyKANLayer: $784 \to 128,\; k=4$};
\node[normactbox, below=of l1_mlp] (n1_mlp) {LayerNorm ($128$)};
\node[mlpkanbox, below=of n1_mlp] (l2_mlp) {ChebyKANLayer: $128 \to 64,\; k=4$};
\node[normactbox, below=of l2_mlp] (n2_mlp) {LayerNorm ($64$)};
\node[headbox, below=of n2_mlp] (l3_mlp) {ChebyKANLayer: $64 \to 10,\; k=4$};
\node[subcap, below=of l3_mlp] (sc_mlp) {(b) Dense Chebyshev without conv., $k=4$};

\node[headerbox, right=0.6cm of h_mlp] (h_cnn) {{CNN-3C-AAP (Baseline)}};
\node[inputbox, below=of h_cnn] (in_cnn) {Input: $(B, 1, 28, 28)$};

\node[cnnbox, below=of in_cnn] (c1_cnn) {Conv2d: $1 \to c_1,\; 3\times 3$ (without bias)};
\node[normactbox, below=of c1_cnn] (na1_cnn) {BatchNorm2d + GELU};
\node[poolbox, below=of na1_cnn] (p1_cnn) {MaxPool2d ($2\times 2$)};

\node[cnnbox, below=of p1_cnn] (c2_cnn) {Conv2d: $c_1 \to c_2,\; 3\times 3$ (without bias)};
\node[normactbox, below=of c2_cnn] (na2_cnn) {BatchNorm2d + GELU};
\node[poolbox, below=of na2_cnn] (p2_cnn) {MaxPool2d ($2\times 2$)};

\node[cnnbox, below=of p2_cnn] (c3_cnn) {Conv2d: $c_2 \to c_3,\; 3\times 3$ (without bias)};
\node[normactbox, below=of c3_cnn] (na3_cnn) {BatchNorm2d + GELU};
\node[poolbox, below=of na3_cnn] (gap_cnn) {AdaptiveAvgPool2d ($1\times 1$) + Flatten};

\node[headbox, below=of gap_cnn] (fc_cnn) {Linear: $c_3 \to 10$};
\node[subcap, below=of fc_cnn] (sc_cnn) {(c) Classical CNN, $(32,64,128)$};

\end{tikzpicture}%
}
\caption{Side-by-side comparison of the three architectures evaluated on Fashion-MNIST (without arrows between layers, trained under the \texttt{AdamW} + \texttt{CosineAnnealingLR} configuration, 25 epochs, batch size 64): \textbf{(a) EA-ChebyKANConv \& MLP}, a convolutional architecture combining three \texttt{ChebyKANConv2d} layers ($3\times 3$, degree $k=4$, channels $(16,32,64)$, adaptive parameters $\mu$ and $\theta$), \texttt{BatchNorm2d}, \texttt{GELU}, pooling and a linear head; \textbf{(b) ChebyKAN}, a dense baseline flattening the image into a vector of dimension $784$ and applying three \texttt{ChebyKANLayer} layers ($k=4$) with \texttt{LayerNorm}; \textbf{(c) CNN-3C-AAP (Baseline)}, a classical convolutional baseline with three \texttt{Conv2d} blocks ($3\times 3$, without bias, channels $(32,64,128)$) with \texttt{BatchNorm2d}, \texttt{GELU} and a linear head.}
\label{fig:all_three_models_comparison}
\end{figure*}

\begin{figure}[htbp]
\centering
\begin{tikzpicture}[
    node distance=0.14cm,
    box/.style={
        rectangle,
        rounded corners=2pt,
        draw=black!75,
        line width=0.7pt,
        minimum width=5.6cm,
        minimum height=0.52cm,
        align=center,
        font=\sffamily\scriptsize
    },
    headerbox/.style={box, fill=gray!65, text=white, font=\sffamily\bfseries\scriptsize},
    inputbox/.style={box, fill=gray!15},
    kanconvbox/.style={box, fill=orange!35},
    poolbox/.style={box, fill=green!25},
    headbox/.style={box, fill=yellow!35}
]

\node[headerbox] (h_boost) {Simple EA-ChebyKANConv};
\node[inputbox, below=of h_boost] (in_boost) {Input: $(B, 1, 28, 28)$};

\node[kanconvbox, below=of in_boost] (c1_boost) {EA-ChebyKANConv2d: $1 \to 8,\; 3\times 3,\; \text{pad}=1,\; d=3$};
\node[poolbox, below=of c1_boost] (p1_boost) {MaxPool2d ($2\times 2$) $\to (B, 8, 14, 14)$};

\node[kanconvbox, below=of p1_boost] (c2_boost) {EA-ChebyKANConv2d: $8 \to 16,\; 3\times 3,\; \text{pad}=1,\; d=3$};
\node[poolbox, below=of c2_boost] (p2_boost) {MaxPool2d ($2\times 2$) $\to (B, 16, 7, 7)$};

\node[headbox, below=of p2_boost] (fc_boost) {ChebyKANLayer: $16 \times 7 \times 7 \to 10,\; d=5$};

\end{tikzpicture}
\caption{Simple EA-ChebyKANConv architecture (without arrows between layers and without active \texttt{BatchNorm2d} normalisation): two \texttt{EA-ChebyKANConv2d} convolutional layers ($3\times 3$, \texttt{padding=1}, degree $d=3$, stages $1 \to 8$ then $8 \to 16$) each followed by a \texttt{MaxPool2d(2, 2)} ($28\times 28 \to 14\times 14 \to 7\times 7$) and an output \texttt{ChebyKANLayer} ($16 \times 7 \times 7 \to 10$, degree $d=5$).}
\label{fig:mnist_chebykan_boosted}
\end{figure}
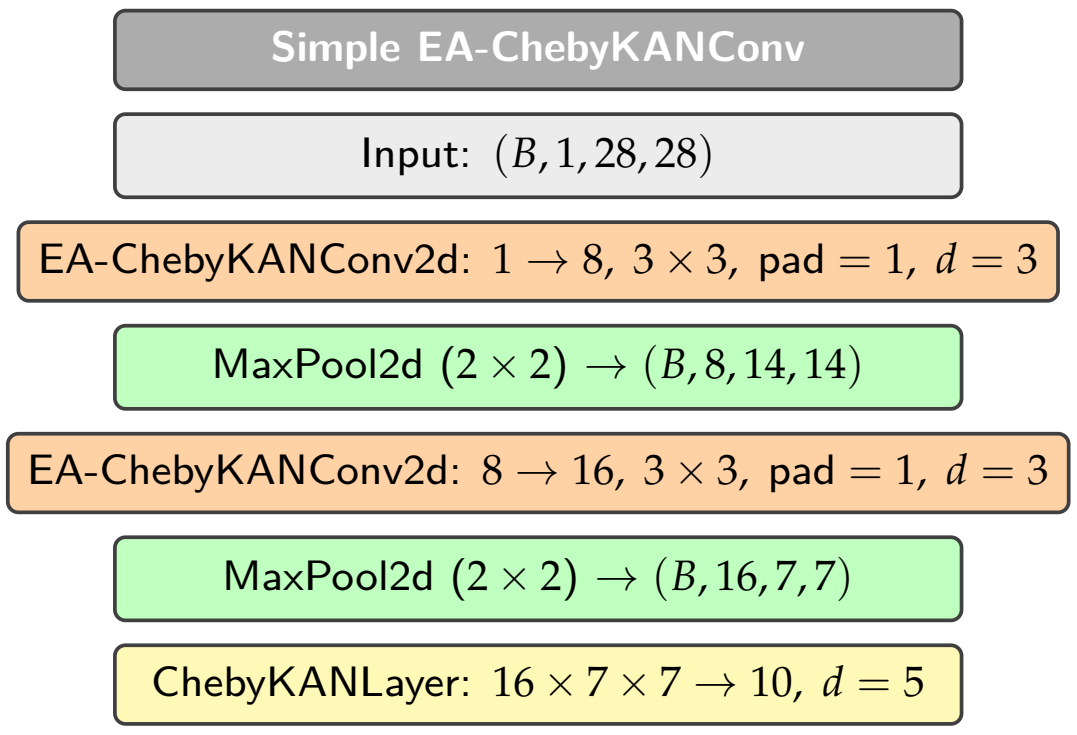

\begin{figure*}[htbp]
\centering
\begin{tikzpicture}[
    node distance=0.14cm,
    box/.style={
        rectangle,
        rounded corners=2pt,
        draw=black!75,
        line width=0.7pt,
        minimum width=5.1cm,
        minimum height=0.50cm,
        align=center,
        font=\sffamily\scriptsize
    },
    headerbox/.style={
        box, fill=gray!65, text=white,
        font=\sffamily\bfseries\scriptsize
    },
    inputbox/.style={box, fill=gray!15},
    normbox/.style={box, fill=purple!18},
    kanbox/.style={box, fill=orange!35},
    cnnbox/.style={box, fill=blue!18},
    actbox/.style={box, fill=cyan!22},
    poolbox/.style={box, fill=green!25},
    headbox/.style={box, fill=yellow!35},
    subcap/.style={
        rectangle,
        draw=none,
        fill=none,
        minimum width=5.1cm,
        align=center,
        font=\sffamily\scriptsize\itshape,
        text=black!85
    }
]


\node[headerbox] (h_kan)
{EA-ChebyKANConv for EuroSAT};

\node[inputbox, below=of h_kan] (in_kan)
{Input: $(B,3,H,W)$};

\node[kanbox, below=of in_kan] (c1_kan)
{EA-ChebyKANConv2d: $3 \to 16,\quad 3\times3,\quad d=\text{degree}$};

\node[poolbox, below=of c1_kan] (p1_kan)
{MaxPool2d: $2\times2$};

\node[kanbox, below=of p1_kan] (c2_kan)
{EA-ChebyKANConv2d: $16 \to 32,\quad 3\times3,\quad d=\text{degree}$};

\node[poolbox, below=of c2_kan] (p2_kan)
{MaxPool2d: $2\times2$};

\node[poolbox, below=of p2_kan] (gap_kan)
{AdaptiveAvgPool2d: $1\times1$};

\node[inputbox, below=of gap_kan] (flat_kan)
{Flatten: $32$ features};

\node[headbox, below=of flat_kan] (fc_kan)
{Linear: $32 \to \texttt{NUM\_CLASSES}$};

\node[subcap, below=of fc_kan] (sc_kan)
{(a) EA-ChebyKANConv};


\node[headerbox, right=1.1cm of h_kan] (h_cnn){CNNNet for EuroSAT};

\node[inputbox, below=of h_cnn] (in_cnn)
{Input: $(B,3,H,W)$};

\node[cnnbox, below=of in_cnn] (c1_cnn)
{Conv2d: $3 \to 16,\quad 3\times3,\quad \text{padding}=1$};

\node[actbox, below=of c1_cnn] (a1_cnn)
{ReLU};

\node[poolbox, below=of a1_cnn] (p1_cnn)
{MaxPool2d: $2\times2$};

\node[cnnbox, below=of p1_cnn] (c2_cnn)
{Conv2d: $16 \to 32,\quad 3\times3,\quad \text{padding}=1$};

\node[actbox, below=of c2_cnn] (a2_cnn)
{ReLU};

\node[poolbox, below=of a2_cnn] (p2_cnn)
{MaxPool2d: $2\times2$};

\node[poolbox, below=of p2_cnn] (gap_cnn)
{AdaptiveAvgPool2d: $1\times1$};

\node[inputbox, below=of gap_cnn] (flat_cnn)
{Flatten: $32$ features};

\node[headbox, below=of flat_cnn] (fc_cnn)
{Linear: $32 \to \texttt{NUM\_CLASSES}$};

\node[subcap, below=of fc_cnn] (sc_cnn)
{(b) CNNNet: classical convolutions};


\node[headerbox, right=0.61cm of h_cnn] (h_dense)
{PureDenseChebyKAN ($32\times32$)};

\node[inputbox, below=of h_dense] (in_dense)
{Input: $(B,3,32,32) \to \text{Flatten: } 3072$};

\node[normbox, below=of in_dense] (ln0_dense)
{LayerNorm: $3072$};

\node[kanbox, below=of ln0_dense] (k1_dense)
{ChebyKANLayer: $3072 \to 16,\quad d=3$};

\node[normbox, below=of k1_dense] (ln1_dense)
{LayerNorm: $16$};

\node[kanbox, below=of ln1_dense] (k2_dense)
{ChebyKANLayer: $16 \to 8,\quad d=3$};

\node[normbox, below=of k2_dense] (ln2_dense)
{LayerNorm: $8$};

\node[headbox, below=of ln2_dense] (k3_dense)
{ChebyKANLayer: $8 \to \texttt{NUM\_CLASSES},\quad d=3$};

\node[subcap, below=of k3_dense] (sc_dense)
{(c) PureDenseChebyKAN($\approx 203\text{k}$ params)};

\end{tikzpicture}

\caption{Architectures of the models compared on EuroSAT.
(a) \texttt{EA-ChebyKANConv for EuroSAT}, composed of two
\texttt{EA-ChebyKANConv2d} layers ($3\times3$), with respectively
16 and 32 output channels, followed by MaxPooling,
\texttt{AdaptiveAvgPool2d} ($1\times1$), \texttt{Flatten} and a linear layer.
(b) \texttt{CNNNet}, consisting of two classical
convolutional \texttt{Conv2d} layers ($3\times3$, padding=1),
with 16 and 32 output channels, followed by ReLU and MaxPooling,
then global pooling and a linear layer.
(c) \texttt{PureDenseChebyKAN}, a dense baseline operating on flattened
$32\times32\times3$ images ($3072$ dimensions) via
\texttt{ChebyKANLayer} blocks ($d=3$, widths $16 \to 8 \to \texttt{NUM\_CLASSES}$)
and \texttt{LayerNorm} ($\approx 203\text{k}$ parameters).}

\label{fig:chebykan_cnn_architectures}
\end{figure*}

\FloatBarrier

\begin{table}[htbp]
\centering
\caption{Hyperparameter search space.}
\label{tab:hyperparams_values}
\begin{tabular}{ll}
\toprule
Hyperparameter & Values \\
\midrule
Learning rate (\emph{Learning Rate}) & $\{0{,}0001,\, 0{,}0005,\, 0{,}001\}$ \\
Weight decay (\emph{Weight Decay}) & $\{0,\, 0{,}00001,\, 0{,}0001\}$ \\
Batch size (\emph{Batch Size}) & $\{32,\, 64,\, 128\}$ \\
\bottomrule
\end{tabular}
\end{table}

Besides these three parameters, the number of training epochs is also adjusted empirically during model selection.

\subsubsection{Loss Function}
\label{subsubsec:loss_function}

For all the models evaluated, categorical cross-entropy constitutes the main optimisation criterion:
\begin{equation}
\mathcal{L}_{\mathrm{ce}} = -\sum_{i=1}^{N} \sum_{c=1}^{C} y_{i,c} \log(p_{i,c}),
\label{eq:ce_loss}
\end{equation}
where $N$ denotes the number of samples, $C$ the number of classes, $y_{i,c}$ the indicator of the true class and $p_{i,c}$ the predicted probability.

For KAN-type architectures, Liu et al.~\cite{liu2025}
introduce two additional regularisation terms
in order to favour the structural sparsity of the network. In the loss below, $\boldsymbol{\Phi}_l$ denotes the KAN layer matrices of Liu et al., distinct from the polynomial feature tensor $\Phi$ defined in Eq.~(\ref{eq:cheby_feature_tensor}).

\begin{equation}
\mathcal{L}_{\mathrm{reg}}
=
\mathcal{L}_{\mathrm{ce}}
+
\lambda
\left[
\mu_1
\sum_{l=1}^{L-1}
\left\|\boldsymbol{\Phi}_l\right\|_1
+
\mu_2
\sum_{l=1}^{L-1}
S(\boldsymbol{\Phi}_l)
\right].
\label{eq:kan_reg_loss}
\end{equation}

The entropy associated with layer $l$ is defined by:
\begin{equation}
S(\boldsymbol{\Phi}_l)
=
-\sum_{i=1}^{n_{\mathrm{in}}}
\sum_{j=1}^{n_{\mathrm{out}}}
\frac{|\phi_{i,j}|}
{\|\boldsymbol{\Phi}_l\|_1}
\log\left(
\frac{|\phi_{i,j}|}
{\|\boldsymbol{\Phi}_l\|_1}
\right).
\label{eq:kan_entropy}
\end{equation}

Our preliminary trials having shown that adding these penalties slowed convergence without improving classification accuracy, we retained $\lambda = 0$ for all training runs. For $\lambda = 0$, the additional regularisation terms vanish: all models, including \texttt{EA-ChebyKANConv}, are therefore trained using the same categorical cross-entropy loss function~\eqref{eq:ce_loss}

\subsubsection{Hardware Environment}
\label{subsubsec:hardware}

All the experiments and the training of our \texttt{EA-ChebyKANConv} model were run locally on a workstation equipped with a 3rd-generation Intel Core~i7 processor, $16$~GB of random-access memory (RAM) and a dedicated NVIDIA~Quadro~K2000 graphics processor with $2$~GB of video memory (VRAM), and on Google Colab with a T4. The experiments were therefore run on two different machines, and no run is attributed to a machine in the present version; the reported training times are therefore not directly comparable and must be re-measured on a single machine.

\subsubsection{Results and Discussion}\label{subsubsec:results}

We carried out a hyperparameter search by grid search (\emph{grid search}), testing several different combinations for each model, taking up the experimental setting and the reference parameters of the paper \emph{Convolutional Kolmogorov-Arnold Networks} (Alexander Dylan Bodner, Antonio Santiago Tepsich, Jack Natan Spolski and Santiago Pourteau, Universidad de San Andrés). For the KAN models, we carried out separate grid searches for KAN grid sizes of 10 and 20 (grid size associated with B-splines), since the number of parameters increases sharply with grid size and we wished to compare how accuracy changes as it varies. Another hyperparameter that could be considered is the degree of the B-splines; we chose not to optimise it and to fix it at degree 3, as recommended by the KAN authors by default and because of the common use of cubic splines, while keeping a degree low enough to limit overfitting. In our experiments, we apply this protocol to our Chebyshev polynomial-based architectures (\textbf{EA-ChebyKANConv}, \textbf{EA-ChebyKANConv \& MLP 1}, \textbf{EA-ChebyKANConv (1)}, \textbf{ChebyKAN (Dense KAN)} and \textbf{Simple EA-ChebyKANConv}) as well as to the \textbf{CNN-3C-AAP (Baseline)} and \textbf{ResCNN-AAP (Baseline)} variants. Because of the high training times of these models, we gave up $K$-fold cross-validation (\emph{K-Fold Cross Validation}) and instead split the training set into training (\emph{train}) and validation (\emph{valid}) subsets in order to tune the hyperparameters. Once the best configurations are identified on these sets, we merge the training and validation data, train the final model with the optimal hyperparameters on the combined set, then report the final performance on the test set. The values tested for each hyperparameter are summarised in Table~\ref{tab:hyperparams_values}. The selected hyperparameters and the random seeds for the other Fashion-MNIST runs are not reported in this version and must be supplied. The top row (Simple EA-ChebyKANConv, our model) was re-run for this version: plain \texttt{ToTensor()} inputs (no normalisation), the full 60,000 training images and 10,000 test images, seed 42, 15 epochs, batch size 128, AdamW with learning rate $2\times10^{-3}$, \texttt{CosineAnnealingLR} and label smoothing $0.05$. In Table~\ref{tab:fashion_mnist_comparison}, only the top row (Simple EA-ChebyKANConv, our model) is our own measurement; the other 18 rows are literature reference values from Bodner et al.~\cite{bodner2024}, obtained under a different protocol and not directly comparable.

\begin{table}[htbp]
\centering
\caption{Comparison of performance (overall accuracy, macro precision, recall, F1 score and number of parameters) on the Fashion-MNIST dataset. Only the top row (Simple EA-ChebyKANConv, our model) is our own measurement; the other 18 rows are literature reference values from Bodner et al.~\cite{bodner2024}, obtained under a different protocol and not directly comparable.}
\label{tab:fashion_mnist_comparison}
\begin{tabular}{lccccc}
\toprule
\textbf{Model} & \textbf{Accuracy} & \textbf{Precision} & \textbf{Recall} & \textbf{F1 Score} & \textbf{\#Params} \\
\midrule
\textbf{Simple EA-ChebyKANConv (Our Model)} & \textbf{91.17\%} & \textbf{91.20\%} & \textbf{91.17\%} & \textbf{91.18\%} & \textbf{52.10K} \\
CNN (Medium, more convs) & 89.56\% & 89.60\% & 89.56\% & 89.55\% & 6.93K \\
CNN (Big) & 89.44\% & 89.40\% & 89.44\% & 89.39\% & 26.62K \\
KANC MLP (Big) ($gs = 10$) & 89.15\% & 89.22\% & 89.15\% & 89.14\% & 33.54K \\
KANC MLP (Big) ($gs = 20$) & 89.11\% & 89.05\% & 89.11\% & 89.06\% & 38.48K \\
KANC MLP (Medium) ($gs = 10$) & 88.99\% & 88.97\% & 88.99\% & 88.96\% & 9.94K \\
KANC MLP (Medium) ($gs = 20$) & 88.90\% & 88.85\% & 88.90\% & 88.83\% & 14.89K \\
KKAN (Medium) ($gs = 20$) & 88.56\% & 88.52\% & 88.56\% & 88.52\% & 74.88K \\
CNN (Medium) & 88.34\% & 88.20\% & 88.34\% & 88.22\% & 3.02K \\
KANC MLP (Small) ($gs = 20$) & 88.15\% & 88.02\% & 88.15\% & 87.94\% & 8.01K \\
KKAN (Small) ($gs = 10$) & 88.01\% & 87.87\% & 88.01\% & 87.76\% & 22.80K \\
KKAN (Small) ($gs = 20$) & 87.94\% & 87.80\% & 87.94\% & 87.72\% & 38.00K \\
Conv \& KAN (Medium) ($gs = 10$) & 87.92\% & 87.84\% & 87.92\% & 87.80\% & 38.01K \\
KKAN (Medium) ($gs = 10$) & 87.91\% & 88.37\% & 87.91\% & 87.99\% & 44.93K \\
Conv \& KAN (Medium) ($gs = 20$) & 87.90\% & 88.08\% & 87.90\% & 87.95\% & 63.01K \\
Conv \& KAN (Small) ($gs = 20$) & 87.67\% & 87.74\% & 87.67\% & 87.59\% & 31.53K \\
Conv \& KAN (Small) ($gs = 10$) & 87.55\% & 87.37\% & 87.55\% & 87.42\% & 19.03K \\
KANC MLP (Small) ($gs = 10$) & 87.43\% & 87.41\% & 87.43\% & 87.41\% & 5.31K \\
CNN (Small) & 87.10\% & 87.08\% & 87.10\% & 87.01\% & 1.54K \\
\bottomrule
\end{tabular}
\end{table}

\begin{table*}[htbp]
\centering
\caption{Comparison of performance (number of parameters, best accuracy, precision, recall, F1 score and total training time) between \textbf{EA-ChebyKANConv (1)} and \textbf{ResCNN-AAP} on the Fashion-MNIST dataset.}
\label{tab:chebykannet_vs_baselinecnn_with_time}
\footnotesize
\setlength{\tabcolsep}{4pt}
\resizebox{\textwidth}{!}{%
\begin{tabular}{lcccccc}
\toprule
\textbf{Model} & \textbf{Params} & \textbf{Acc. (\%)} & \textbf{Prec. (\%)} & \textbf{Recall (\%)} & \textbf{F1 (\%)} & \textbf{Time (s)} \\
\midrule
\textbf{EA-ChebyKANConv (1)} & \textbf{100\,482} & \textbf{90.56} & \textbf{90.60} & \textbf{90.56} & \textbf{90.55} & \textbf{353.6} \\
ResCNN-AAP & 104\,906 & 90.82 & 90.89 & 90.82 & 90.82 & 303.9 \\
\bottomrule
\end{tabular}%
}
\end{table*}

\begin{table*}[htbp]
\centering
\caption{Comparison of performance (number of parameters, best accuracy, precision, recall, F1 score and total training time) of \textbf{EA-ChebyKANConv \& MLP 1}, \textbf{ChebyKAN (Dense KAN)} and \textbf{CNN-3C-AAP (Baseline)(3 Residual Convolutional Blocks + Adaptive Average Pooling)} on the Fashion-MNIST dataset.}
\label{tab:three_models_fashion_mnist_results}
\footnotesize
\setlength{\tabcolsep}{4pt}
\resizebox{\textwidth}{!}{%
\begin{tabular}{lcccccc}
\toprule
\textbf{Model} & \textbf{Params} & \textbf{Acc. (\%)} & \textbf{Prec. (\%)} & \textbf{Recall (\%)} & \textbf{F1 (\%)} & \textbf{Time (s)} \\
\midrule
\textbf{EA-ChebyKANConv \& MLP 1} & \textbf{117\,676} & \textbf{91.54} & \textbf{91.53} & \textbf{91.54} & \textbf{91.53} & \textbf{646.6} \\
ChebyKAN (Dense KAN) & 546\,304 & 87.88 & 87.81 & 87.88 & 87.80 & 549.1 \\
CNN-3C-AAP (Baseline) & 94\,186 & 92.21 & 92.19 & 92.21 & 92.18 & 544.2 \\
\bottomrule
\end{tabular}%
}
\end{table*}

\begin{table}[htbp]
\centering
\caption{Comparison of the performance of \texttt{EA-ChebyKANConv}, \texttt{CNNNet} and \texttt{PureDenseChebyKAN} on EuroSAT (the PureDenseChebyKAN figures are validation metrics; the EA-ChebyKANConv and CNNNet metrics and training times are from the same run, run 1 of two runs; see Section~\ref{sec:experiments}).}
\label{tab:chebykan_cnn_eurosat}
\begin{tabular}{lccc}
\hline
\textbf{Metric} & \textbf{EA-ChebyKANConv} & \textbf{CNNNet} & \textbf{PureDenseChebyKAN} \\
\hline
Accuracy (\%)       & \textbf{75.41} & 66.31 & 55.74 \\
Precision (\%)      & \textbf{74.09} & 65.89 & 56.47 \\
Recall (\%)         & \textbf{74.60} & 65.50 & 55.59 \\
F1-score (\%)       & \textbf{73.93} & 62.79 & 55.82 \\
Parameters          & 20,832 & \textbf{5,418} & 203,632 \\
Training time (s)  & 358.18 & 263.92 & \textbf{209.16} \\
\hline
\end{tabular}
\end{table}

\FloatBarrier

The analysis of the results obtained on Fashion-MNIST and EuroSAT highlights the flexibility of the proposed convolutional architectures, based on Chebyshev polynomials, as well as their ability to achieve competitive performance depending on the configurations considered. On Fashion-MNIST, the different architectures studied show an increase in performance, with an accuracy of 91.17\,\% for \texttt{Simple EA-ChebyKANConv}, in an inter-study comparison with the literature values of Table~\ref{tab:fashion_mnist_comparison}, 90.56\,\% for \texttt{EA-ChebyKANConv (1)} and 91.54\,\% for \texttt{EA-ChebyKANConv \& MLP 1}, accompanied by respective F1 scores of 91.18\,\%, 90.55\,\% and 91.53\,\%. The simple architecture is therefore only $0.37$~percentage points behind EA-ChebyKANConv \& MLP 1 in accuracy. This last architecture stands out in particular from \texttt{ChebyKAN (Dense KAN)}, obtaining better accuracy with about 4.6 times fewer parameters, while remaining slightly behind the \texttt{CNN-3C-AAP (Baseline)} in terms of accuracy. On EuroSAT, \texttt{EA-ChebyKANConv} clearly outperforms the two baselines on all classification metrics; it gains $9.10$~percentage points in accuracy ($75.41\,\%$ versus $66.31\,\%$) and $11.14$~points in F1 score ($73.93\,\%$ versus $62.79\,\%$) compared with \texttt{CNNNet}, while outperforming \texttt{PureDenseChebyKAN} by $19.67$~points in accuracy ($55.74\,\%$) and $18.11$~points in F1 score ($55.82\,\%$) with almost ten times fewer parameters ($20\,832$ versus $203\,632$). Against CNNNet, however, the EA model uses 3.84 times as many parameters ($20\,832$ versus $5\,418$), so the accuracy gain over CNNNet is confounded with model size. (PureDenseChebyKAN used $32\times32$ resized inputs and its figures are validation metrics from an 80/20 split, while the EA-ChebyKANConv and CNNNet figures are test metrics on 2\,835 images at $64\times64$ from the Hugging Face dataset; the three protocols differ in resolution, evaluation split and data source, so the comparison is not equalised.) These improvements may be linked to the ability of Chebyshev polynomial functions to approximate complex nonlinear relations, offering greater flexibility in the representation and extraction of features. In particular, their integration within the KAN framework makes it possible to learn more flexible transformations than those associated with classical convolutional filters, which may favour discrimination between classes with similar visual or spectral features. Moreover, the different configurations tested make it possible to study the influence of the polynomial degree \(k\) on the behaviour of the model. Increasing this degree enriches the nonlinear representation capacity, but also leads to a rise in the number of parameters and in the computational cost. It is therefore not systematically a matter of favouring the highest degrees, but rather of identifying a configuration offering a relevant trade-off between expressivity, accuracy and complexity. No paired comparison in this paper shows fewer parameters than a classical CNN at comparable accuracy; the demonstrated parameter saving is against dense ChebyKAN (4.64 times fewer parameters for EA-ChebyKANConv \& MLP 1). However, the performance gains observed on EuroSAT are accompanied by an increase in training time of about 35.7\,\% longer than CNNNet (and 71.2\,\% longer than PureDenseChebyKAN, the fastest model), illustrating the trade-off between representation quality and training cost. The EA-ChebyKANConv and CNNNet metrics and training times reported here are from the same run (run 1); a second run gave $74.00\,\%$ test accuracy for EA-ChebyKANConv, against $75.41\,\%$ in run 1, so single-run EuroSAT figures carry roughly $1.4$ percentage points of run-to-run variability and no uncertainty estimate is reported. Taken together, these experiments show the potential interest of convolutions based on Chebyshev polynomials as a flexible alternative to classical convolutional architectures, both for the classification of natural images and for that of satellite images.

\section{Experimental Protocol for PDEs: PICN Reproduction and EA-ChebyKANConv-PICN Variant}\label{sec:pde_experiments}

\subsection{Principle of Comparison}

The PDE part is distinct from the Fashion-MNIST and EuroSAT protocol. It aims to determine whether replacing the generator module by EA-ChebyKANConv2d, in architectures that are also smaller and shallower than the PICN baselines, modifies the accuracy of the reconstructed field, the satisfaction of the equation, and convergence within the PICN framework. Two models must be compared: the original PICN reproduced from the paper and, if possible, from the authors' repository; EA-ChebyKANConv-PICN, which replaces the generator module but also uses fewer channels and layers than the PICN baselines, so the comparison is between architectures rather than a controlled, single-factor replacement.

\subsection{Results and Discussion}\label{sec:results}

Throughout this section, relative $L^2$ errors are rounded to three significant figures.

\subsubsection{Example: Physical Field on a Bird-Shaped Domain}

Consider the following two-dimensional problem defined on a bird-shaped domain $\Omega \subset \mathbb{R}^2$. The boundary $\partial\Omega$ of this domain is defined parametrically by:
\begin{equation}
    \partial\Omega = \left\{ (\rho(\theta)\cos\theta,\, \rho(\theta)\sin\theta) : \rho(\theta) = e^{\sin\theta}\sin^2 3\theta + e^{\cos\theta}\cos^2 3\theta,\; \theta \in [0, 2\pi] \right\},
    \label{eq:bird_boundary}
\end{equation}
where $(\rho, \theta)$ denote the polar coordinates of the point $(x, y)$, satisfying $(x, y) = (\rho\cos\theta, \rho\sin\theta)$.

The partial differential equation $\Delta u + \sin(u^2) = f$ is solved on this domain, with Dirichlet boundary conditions imposed along $\partial\Omega$, where the source term is $f(x,y) = -\cos(5xy+5y)\bigl[(5+5x)^2 + (5y)^2\bigr] + \sin\bigl(\cos^2(5xy+5y)\bigr)$. The exact solution is given by:
\begin{equation}
    u(x, y) = \cos(kxy +ky), k=5
    \label{eq:bird_exact}
\end{equation}

\begin{figure}[htbp]
    \centering
    \includegraphics[width=0.85\textwidth]{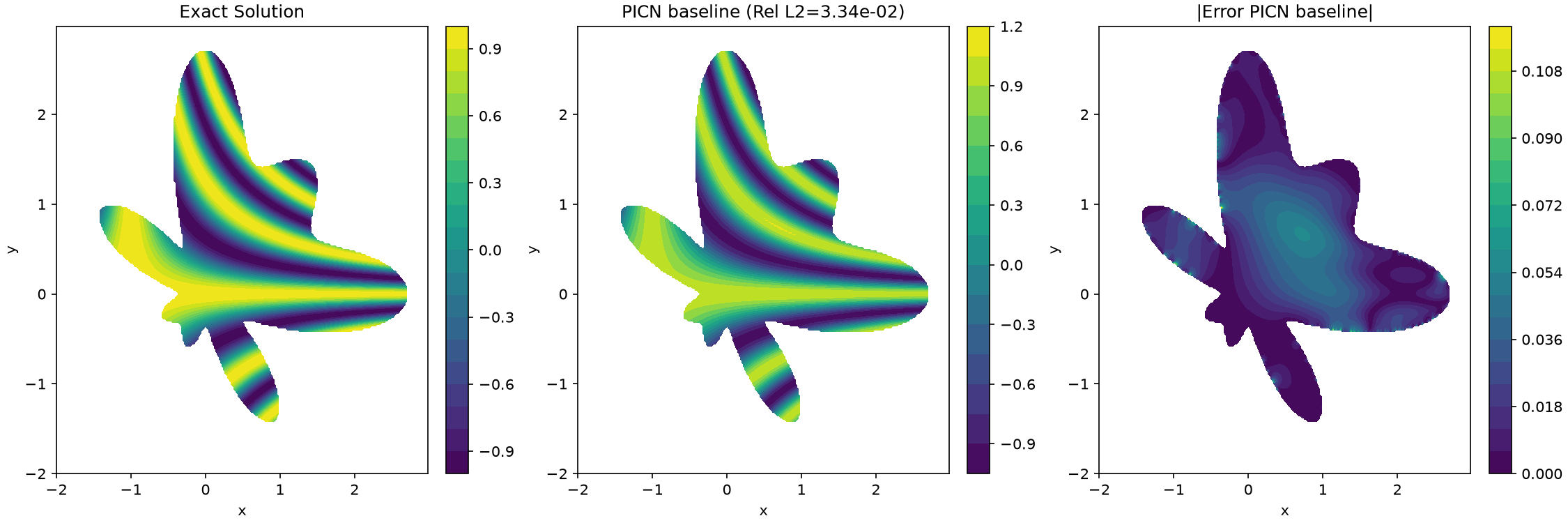}
    \caption{Physics-informed ConvNet (PICN): predicted field, truth and error on the bird-shaped domain. The baseline was re-run for this version (see text); the truth panel now spans $[-1,1]$, as the exact solution requires.}
    \label{fig:PICN}

    \vspace{0.5cm} 

    \includegraphics[width=0.8\textwidth]{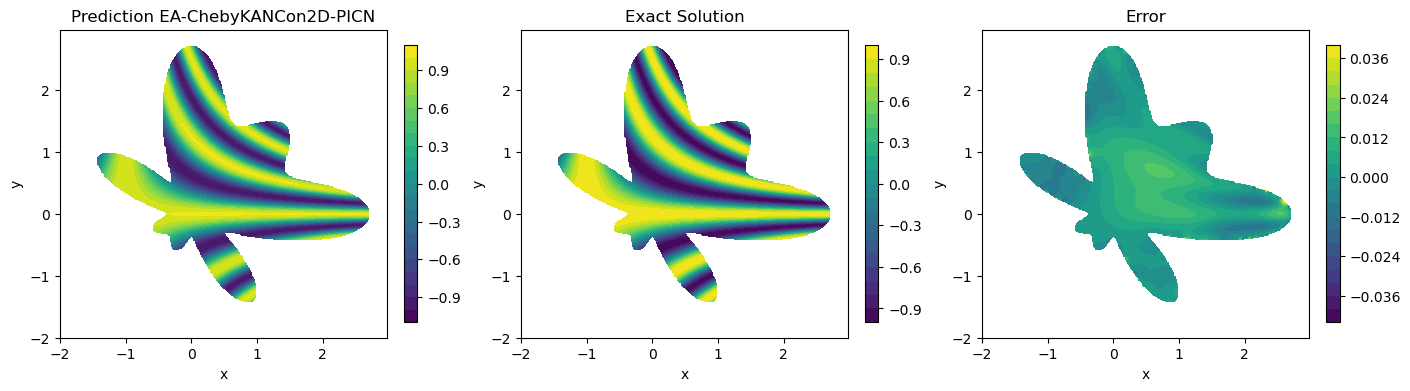}
    \caption{Physics-informed EA-ChebyKANConv2d: predicted field, exact solution and error on the bird-shaped domain.}
    \label{fig:EA-ChebyKAN}
\end{figure}

\begin{figure}[htbp]
    \centering
    \includegraphics[width=0.8\textwidth]{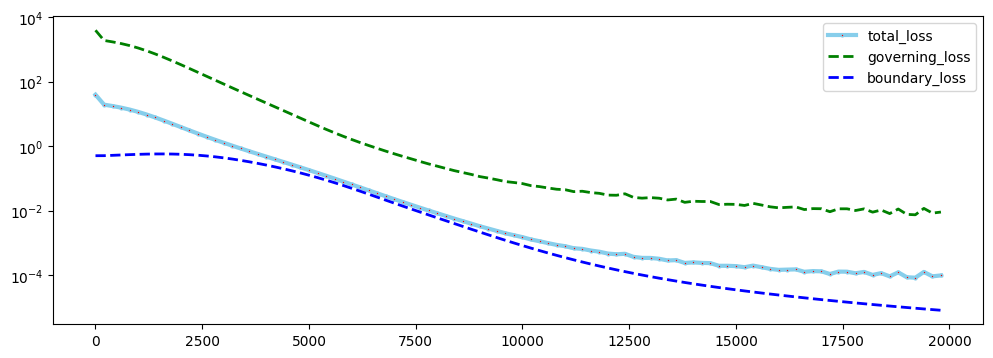}
    \caption{Physics-informed ConvNet (PICN): loss curves (total, governing and boundary losses) over 20,000 epochs.}
    \label{fig:PICN-curves}

    \vspace{0.5cm} 

    \includegraphics[width=0.8\textwidth]{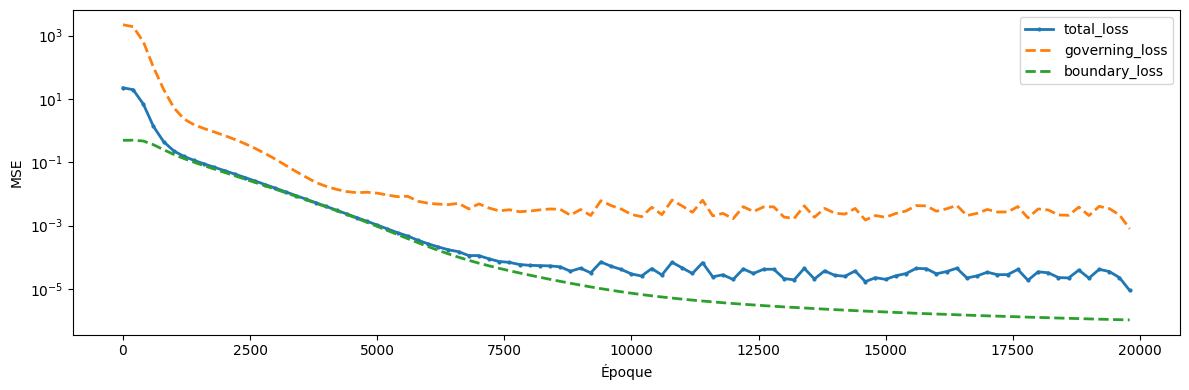}
    \caption{Physics-informed EA-ChebyKANConv2d: loss curves (total, governing and boundary losses) over 20,000 epochs. [Axis label in the figure reads `Époque' (French) --- figure to be regenerated with English labels.]}
    \label{fig:EA-ChebyKAN-curves}
\end{figure}

In this study, we substitute the standard convolutional architecture (CNN) with our model \textbf{EA-ChebyKANConv2d} within the physics-informed framework (\textbf{PICN}). Unlike classical convolutional layers, which struggle to capture finely the local variations along curved and irregular boundaries, the \textbf{EA-ChebyKANConv2d} operator exploits an enriched representation making it possible to follow the complex geometry of the bird-shaped domain and to better approximate high-order spatial derivatives. The differences between the prediction obtained by \textbf{EA-ChebyKANConv2d} and the exact solution, as well as the evolution of the loss curves during training, are illustrated in Figures~\ref{fig:EA-ChebyKAN} and~\ref{fig:EA-ChebyKAN-curves}.
Our model uses the same experimental configuration as that adopted for the reference PICN models\citep{shi2024}. Thus, the training points are uniformly distributed in the computational domain, with a spacing of \(0.02\). The boundary loss is computed from 800 points whose angles are uniformly distributed. The weighting ratio between the governing-equation loss and the boundary loss is fixed at \(1:99\). Optimisation relies on the Adam algorithm, with a learning rate of \(10^{-4}\). The only specific feature of our architecture lies in the polynomial degree, fixed at $d=5$. Training ran for 20,000 epochs (as shown in Figures~\ref{fig:PICN-curves} and~\ref{fig:EA-ChebyKAN-curves}). The run used NumPy and PyTorch seeds of 0, loss weights $0.01$ on the domain residual and $0.99$ on the boundary term, and a $250\times250$ grid with spacing $0.02$ over $[-2,3)\times[-2,3)$; the relative $L^2$ error is $\|\mathrm{error}\|/\|\mathrm{exact}\|$ computed on the masked domain only (16,507 points). As implemented, the generator output is doubled (field $+$ field). Two stored runs gave relative $L^2$ errors of $1.25\times10^{-2}$ and $1.03\times10^{-2}$; the table reports the second. The PICN baseline was re-run for this version with the same configuration (latent field followed by a standard \texttt{Conv2d} layer with a $3\times3$ kernel, no field doubling), 20,000 epochs, Adam with learning rate $10^{-4}$ and seed 0, giving a relative $L^2$ error of $3.34\times10^{-2}$; the EA model therefore reduces the error by $69.2\,\%$. No original PICN baseline code was supplied, so this baseline is a reconstruction and the authors should confirm it.

\FloatBarrier

\begin{table}[htbp]
    \centering
    \caption{Relative $L^2$ error on the bird-shaped domain: EA-ChebyKANConv-PICN vs PICN baseline. The PICN value is from a reconstruction of the baseline (see text); no original baseline code was supplied.}
    \label{tab:erreur_l2}
    \begin{tabular}{lcc}
        \toprule
        \textbf{$L^2$ Error / Model} & \textbf{EA-ChebyKANConv-PICN } & \textbf{PICN} \\
        \midrule
        $L^2$  & $1.03\times10^{-2}$ & $3.34\times10^{-2}$ \\
        
        \bottomrule
    \end{tabular}
\end{table}

\subsubsection{Example: Approximation of an oscillatory function}

This is a function-approximation example, not a PDE: no differential equation is solved here. Consider the oscillatory function defined on the domain
$\Omega=[0,\pi]^2$ by:
\begin{equation}
f(x,y)=\sin(4x)\cos(4y)
+\frac{1}{2}\sin\bigl(7(x+y)\bigr).
\label{eq:oscillatory-function}
\end{equation}

This experiment aims to evaluate the ability of the two architectures
to approximate a function presenting several oscillatory
components and different spatial frequencies.

The two architectures are trained for $1\,500$ epochs on a $32 \times 32$ spatial grid using the Adam optimiser with a learning rate fixed at $10^{-3}$. The first architecture \textbf{CNN} consists of a standard convolutional network with three $3 \times 3$ convolutional layers (with padding=1) using the $\tanh$ activation function and following a channel progression of $3 \to 16 \to 16 \to 1$, while the second \textbf{EA-ChebyKANConv} rests on a more compact structure with two EA-ChebyKANConv2d layers ($3 \times 3$ kernels, padding=1) with a channel progression of $3 \to 8 \to 1$ and Chebyshev polynomials of degree $d = 4$. The relative errors obtained are presented
in Table~\ref{tab:oscillatory-results}.

\begin{table}[htbp]
\centering
\caption{Results of the approximation of the oscillatory function.}
\label{tab:oscillatory-results}
\begin{tabular}{lc}
\toprule
\textbf{Architecture} & \textbf{L2 (relative error)} \\
\midrule
Classical CNN & $1.81\times10^{-1}$ \\
\texttt{EA-ChebyKANConv2d} & $5.20\times10^{-2}$ \\
\bottomrule
\end{tabular}
\end{table}

\begin{figure}[htbp]
    \centering
    \includegraphics[width=0.95\textwidth]
    {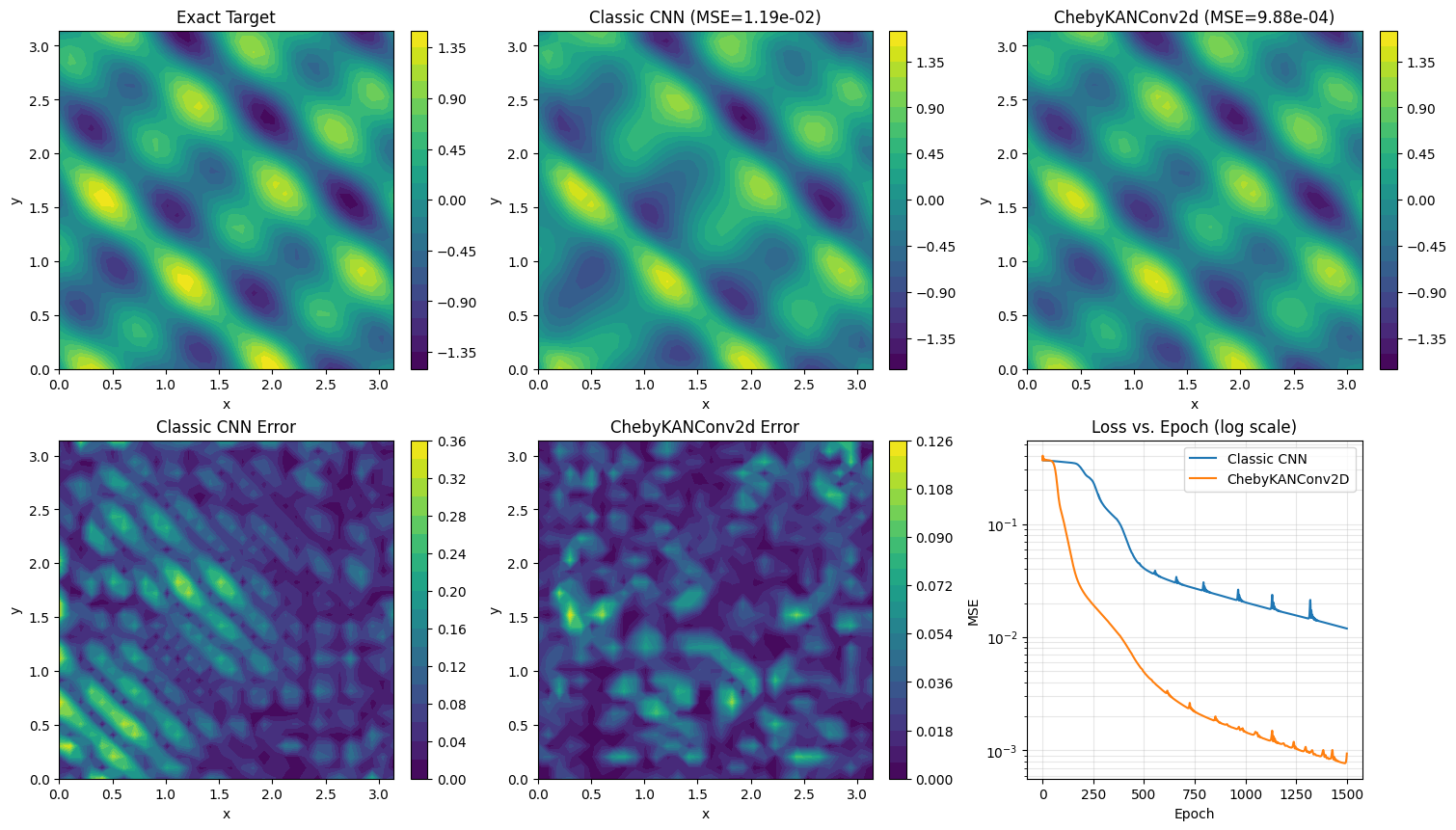}
    \caption{Approximation of the oscillatory function on
    $\Omega=[0,\pi]^2$. Comparison between the reference function,
    the predictions of the classical CNN and of
    \texttt{ChebyKANConv2d}, as well as their respective absolute
    errors.}
    \label{fig:oscillatory}
\end{figure}

The results show that \texttt{EA-ChebyKANConv2d} obtains a
relative error lower than that of the CNN,
as shown in Table~\ref{tab:oscillatory-results}. The visual comparison of the approximations is presented
in Figure~\ref{fig:oscillatory}.

\subsubsection{Example: Helmholtz Equation}

We study the two-dimensional Helmholtz equation on the domain
$\Omega=[0,\pi]^2$, with homogeneous Dirichlet
boundary conditions:
\begin{align}
\Delta u(x,y)+k^2u(x,y)&=f(x,y),
&& (x,y)\in\Omega,\\
u(x,y)&=0,
&& (x,y)\in\partial\Omega.
\label{eq:helmholtz}
\end{align}

The wavenumber is fixed at $k=4$. The source term is defined by
\begin{equation}
f(x,y)=(-18+k^2)\sin(3x)\sin(3y),
\label{eq:helmholtz-source}
\end{equation}
and the corresponding exact solution is
\begin{equation}
u_{\mathrm{exact}}(x,y)=\sin(3x)\sin(3y).
\label{eq:helmholtz-exact}
\end{equation}

The two architectures are trained for $10\,000$ epochs with a learning rate fixed at $10^{-3}$. The first architecture \textbf{PICN} is a convolutional network with three $3 \times 3$ convolutional layers (with padding=1) and $\tanh$ activations, whose number of channels evolves as $3 \to 16 \to 16 \to 1$, while the second \textbf{EA-ChebyKANConv-PICN} comprises two EA-ChebyKANConv2d layers ($3 \times 3$ kernels, padding=1) following the progression $3 \to 16 \to 1$ with a polynomial degree fixed at $d = 4$.

The relative $L^2$ errors obtained are reported in
Table~\ref{tab:helmholtz-results}. The table reports one of three stored runs with the same configuration (10,000 epochs, learning rate $10^{-3}$); the EA-ChebyKANConv-PICN value $6.45\times10^{-2}$ is identical in all three, while the PICN value varies ($1.37\times10^{-1}$ and $1.42\times10^{-1}$ in the other two).

\begin{table}[htbp]
\centering
\caption{Numerical results for the Helmholtz equation.}
\label{tab:helmholtz-results}
\begin{tabular}{lc}
\toprule
\textbf{Architecture} & \textbf{Relative $L^2$ Error} \\
\midrule
PICN & $1.24\times 10^{-1}$ \\
\texttt{EA-ChebyKANConv-PICN}  & $6.45\times10^{-2}$ \\
\bottomrule
\end{tabular}
\end{table}

\begin{figure}[htbp]
    \centering
    \includegraphics[width=0.95\textwidth]
    {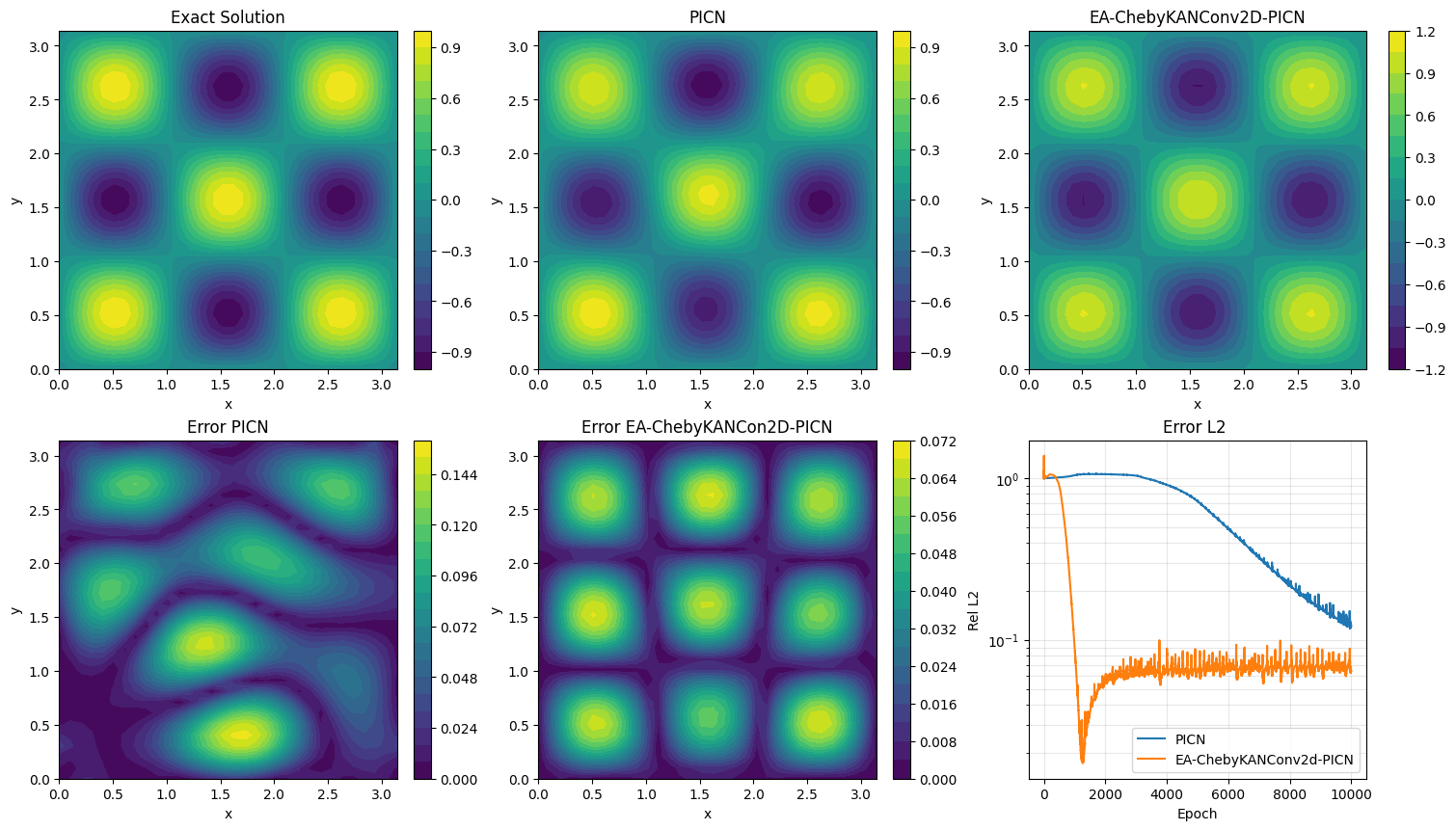}
    \caption{Comparison of the numerical solutions of the Helmholtz
    equation. The figure presents the exact solution, the
    approximations obtained by the classical CNN and
    \texttt{EA-ChebyKANConv-PICN}, as well as the maps
    of their respective absolute errors.}
    \label{fig:helmholtz}
\end{figure}

The results show that the \texttt{EA-ChebyKANConv2d} model offers a more accurate approximation of the exact solution than that obtained with PICN. This improvement is reflected in particular in a significant reduction of the relative $L_2$ error, thus underlining the interest of the polynomial approximation based on Chebyshev polynomials for solving this elliptic problem. Nevertheless, the residual error indicates that the approximation remains improvable and leaves room for further improvements. Figure~\ref{fig:helmholtz} presents a visual comparison of the numerical solutions obtained by the two architectures.

\subsubsection{Example: Convection-Diffusion Equation}

We consider a singularly perturbed convection-diffusion equation on the domain $\Omega=[0,1]^2$, subject to homogeneous boundary conditions:
\begin{equation}
-\varepsilon\left(
\frac{\partial^2u}{\partial x^2}
+\frac{\partial^2u}{\partial y^2}
\right)
+a_x\frac{\partial u}{\partial x}
+a_y\frac{\partial u}{\partial y}
=f(x,y).
\label{eq:convection-diffusion-1}
\end{equation}

The physical parameters are fixed at
$\varepsilon=0.015$ and $a_x=a_y=2$. The exact solution is
defined by
\begin{equation}
\begin{aligned}
u_{\mathrm{exact}}(x,y)
={}&
\left(1-e^{-(1-x)/\varepsilon}\right)\sin(\pi x)\\
&\times
\left(1-e^{-(1-y)/\varepsilon}\right)\sin(\pi y).
\end{aligned}
\label{eq:convection-diffusion-1-exact}
\end{equation}

The source term $f(x,y)$ is determined from this
exact solution by applying the differential operator
associated with the problem.

The two architectures are trained for $10\,000$ epochs on a $40 \times 40$ grid ($N = 40$) to solve a very stiff two-dimensional convection-diffusion equation, with the PICN learning rate fixed at $3\times10^{-3}$ and the EA-ChebyKANConv-PICN learning rate at $1.5\times10^{-3}$ with a cosine-annealing schedule. The first architecture \textbf{PICN} is a standard convolutional network with three $3 \times 3$ convolutional layers (with `padding=1`) and $\tanh$ activations, whose number of channels evolves as $3 \to 16 \to 16 \to 1$, while the second \textbf{EA-ChebyKANConv-PICN} comprises two EA-ChebyKANConv2d layers ($3 \times 3$ kernels, padding=1) following the progression $3 \to 8 \to 1$ with a polynomial degree fixed at $d = 4$. The experiment was re-run for this version with the manufactured source term corrected (the sign error in the boundary-layer factors was fixed; the corrected source was verified against a symbolic computation), using the same configuration and seed 42. The re-run gives relative $L^2$ errors of $6.66\times10^{-3}$ for PICN and $3.42\times10^{-3}$ for EA-ChebyKANConv-PICN (Table~\ref{tab:convection-diffusion-1-results}), so the EA model reduces the error by $48.7\,\%$.

\begin{table}[htbp]
\centering
\caption{Numerical results for the
convection-diffusion problem with $\varepsilon=0.015$. Values from the re-run with the corrected manufactured source term (10,000 epochs, seed 42); the values printed in the previous version belonged to the steep-front example.}
\label{tab:convection-diffusion-1-results}
\begin{tabular}{lc}
\toprule
\textbf{Architecture} & \textbf{Relative $L^2$ Error} \\
\midrule
PICN & $6.66\times10^{-03}$ \\
\texttt{EA-ChebyKANConv-PICN} & $3.42\times10^{-03}$ \\
\bottomrule
\end{tabular}
\end{table}

\begin{figure}[htbp]
    \centering
    \includegraphics[width=0.95\textwidth]
    {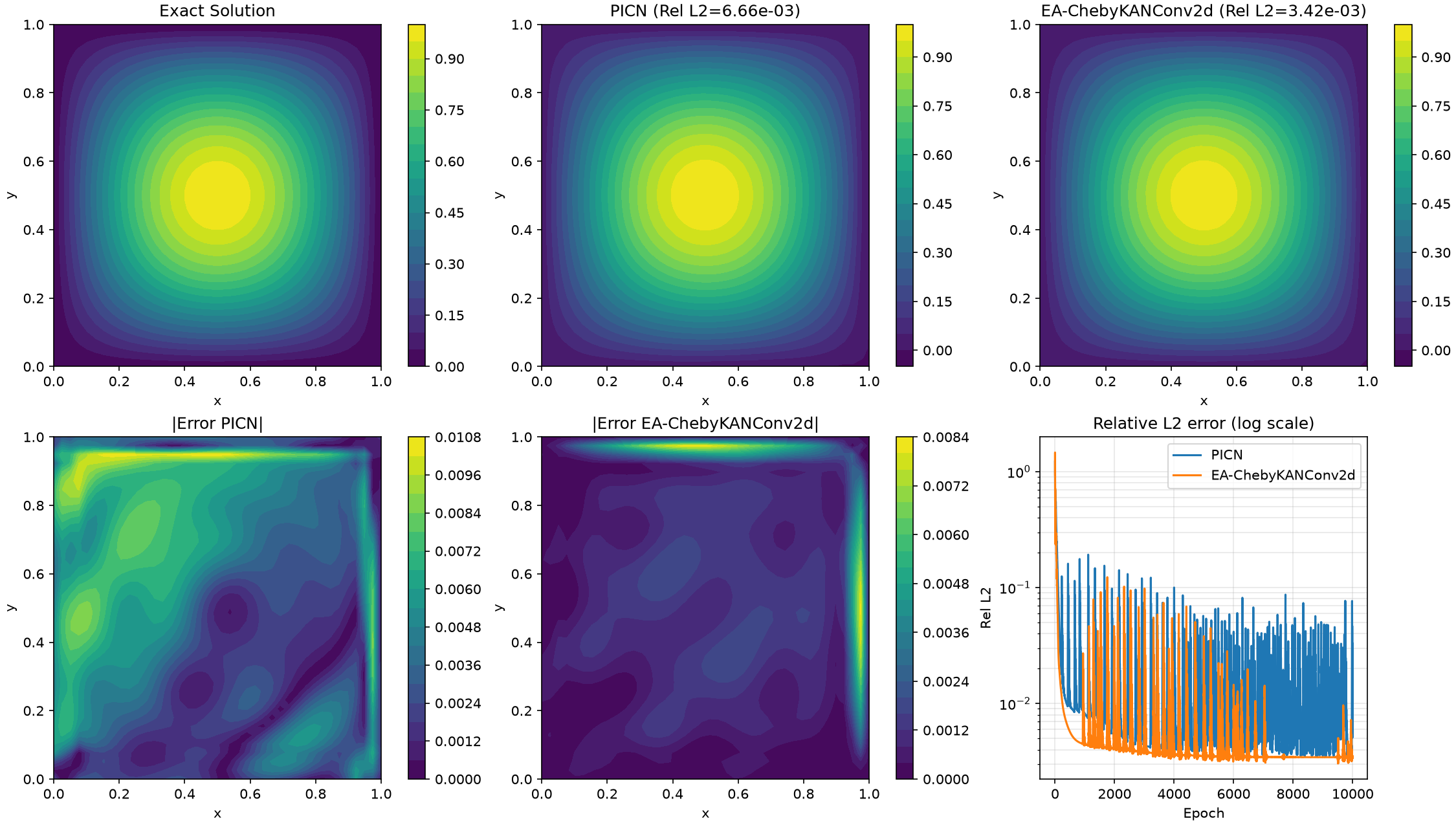}
    \caption{Comparison of the numerical solutions for the
    convection-diffusion problem with $\varepsilon=0.015$.
    The figure presents the exact solution, the predictions
    of PICN and of \texttt{EA-ChebyKANConv-PICN} ($d=4$),
    the corresponding absolute error maps and the evolution of the relative $L^2$ error over the 10,000 epochs. Figure regenerated from the re-run with the corrected source term.}
    \label{fig:convection1}
\end{figure}

The comparison of the solutions and the corresponding
errors is presented in Figure~\ref{fig:convection1}.

\subsubsection{Example: Convection-Diffusion with a Steep Interior Front}

We consider a convection-diffusion problem presenting
a steep interior front on the domain $\Omega=[0,1]^2$,
with homogeneous boundary conditions:
\begin{equation}
-\varepsilon\left(
\frac{\partial^2u}{\partial x^2}
+\frac{\partial^2u}{\partial y^2}
\right)
+a_x\frac{\partial u}{\partial x}
+a_y\frac{\partial u}{\partial y}
=f(x,y).
\label{eq:convection-diffusion-2}
\end{equation}

The parameters are fixed at
$\varepsilon=0.004$, $a_x=a_y=1.5$ and $\alpha=18$.
The exact solution is given by
\begin{equation}
u_{\mathrm{exact}}(x,y)
=
\sin(\pi x)\sin(\pi y)
\tanh\bigl(\alpha(x+y-1)\bigr).
\label{eq:convection-diffusion-2-exact}
\end{equation}

The source term $f(x,y)$ is obtained by substituting this
exact solution into the differential operator of the problem.

The relative $L^2$ errors obtained are reported in
Table~\ref{tab:convection-diffusion-2-results}.

\begin{table}[htbp]
\centering
\caption{Numerical results for the
convection-diffusion problem with a steep interior front.}
\label{tab:convection-diffusion-2-results}
\begin{tabular}{lc}
\toprule
\textbf{Architecture} & \textbf{Relative $L^2$ Error} \\
\midrule
PICN & $1.34\times10^{-2}$ \\
\texttt{EA-ChebyKANConv-PICN}  & $9.88\times10^{-3}$ \\
\bottomrule
\end{tabular}
\end{table}

\begin{figure}[htbp]
    \centering
    \includegraphics[width=0.85\textwidth]
    {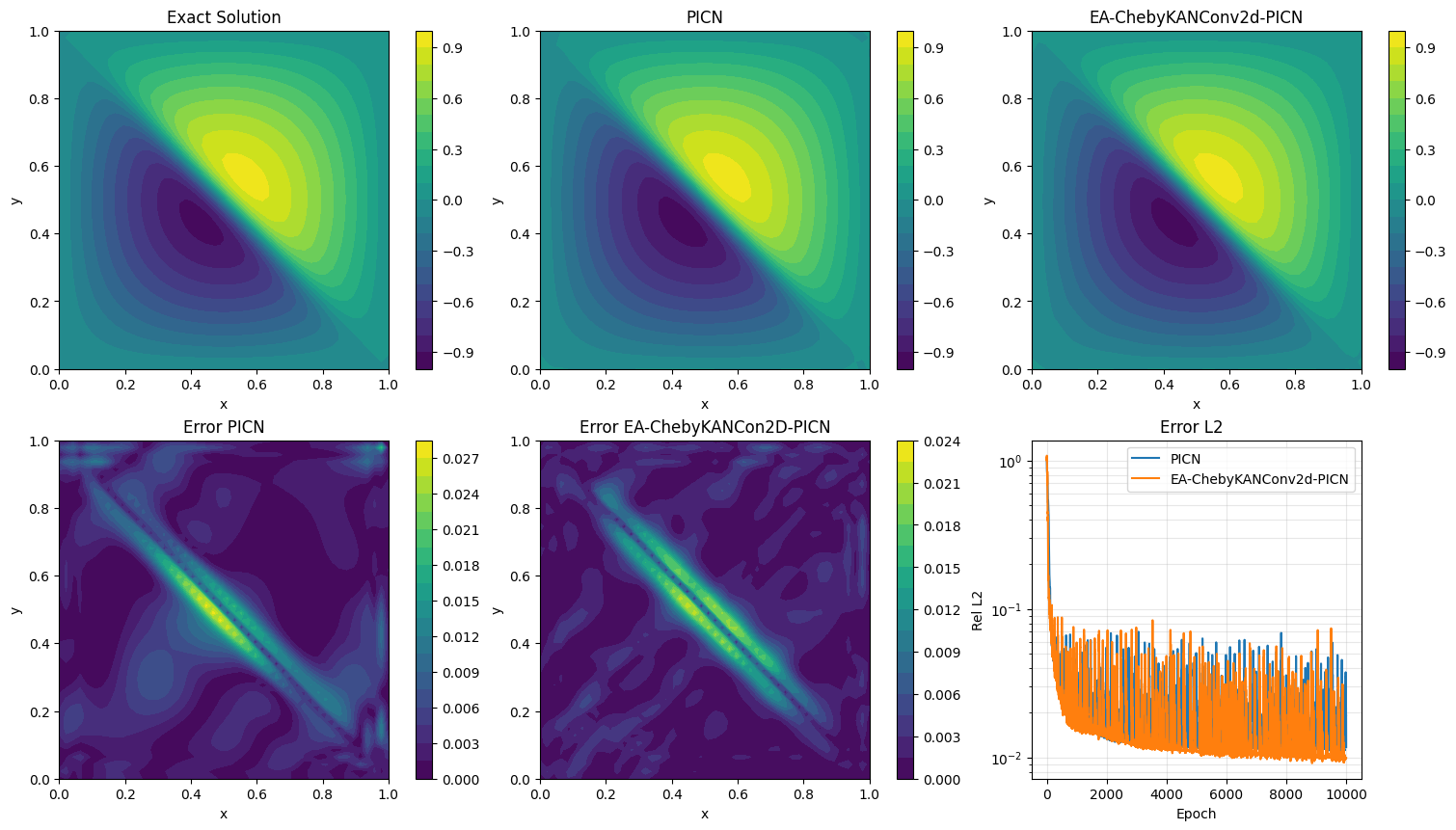}
    \caption{Comparison of the numerical solutions for the
    convection-diffusion problem with a steep interior front.
    The figure presents the exact solution, the predictions of
    PICN and of \texttt{EA-ChebyKANConv-PICN} ($d=4$),
    as well as the corresponding absolute error maps.}
    \label{fig:interior-layer}
\end{figure}

The two architectures are trained for $10\,000$ epochs on a $48 \times 48$ spatial grid using the Adam optimiser with a learning rate fixed at $1\times10^{-3}$. The first architecture \textbf{PICN} consists of a standard convolutional network with three $3 \times 3$ convolutional layers (with padding=1) using the $\tanh$ activation function and following a channel progression of $3 \to 16 \to 16 \to 1$, while the second \textbf{EA-ChebyKANConv-PICN} rests on a more compact structure with three EA-ChebyKANConv2d layers ($3 \times 3$ kernels, padding=1) with a channel progression of $3 \to 8 \to 8 \to 1$ and Chebyshev polynomials of degree $d = 4$.
PICN here obtains a relative $L^2$ error higher than that of
\texttt{EA-ChebyKANConv-PICN}. Figure~\ref{fig:interior-layer} presents the numerical solutions and the spatial distributions of the errors.

\subsubsection{Example: Convection-Diffusion-Reaction Problem with a Wavy Interior Front}

Consider the two-dimensional convection-diffusion-reaction problem defined on the domain $\Omega=[0,1]^2$, governed by the equation:

\begin{equation}
    -\varepsilon \Delta u + \mathbf{b}\cdot\nabla u
    + \kappa u = f(x,y),
    \qquad (x,y)\in\Omega,
    \label{eq:convdiff_reaction}
\end{equation}

with homogeneous Dirichlet boundary conditions imposed on $\partial\Omega$:

\begin{equation}
    u(x,y)=0,\qquad (x,y)\in\partial\Omega.
    \label{eq:convdiff_boundary}
\end{equation}

The parameters of the problem are fixed at
\[
    \varepsilon=0.008,\qquad
    \mathbf{b}=(3.0,\,2.5),\qquad
    \kappa=10.
\]

The exact solution is constructed analytically in the form:

\begin{equation}
    u(x,y)=g_\varepsilon(x)g_\varepsilon(y)
    \frac{1+\tanh\left(\alpha
    \left[y-0.5-0.15\sin(4\pi x)\right]\right)}{2},
    \label{eq:convdiff_exact}
\end{equation}

where $\alpha=24$ controls the stiffness of the wavy interior front and where the function $g_\varepsilon$ is defined by:

\begin{equation}
    g_\varepsilon(s)=
    \frac{\sin(\pi s)\left(1-e^{-(1-s)/\varepsilon}\right)}
    {1-e^{-1/\varepsilon}}.
    \label{eq:boundary_layer}
\end{equation}

The source term $f(x,y)$ is obtained by substituting the exact solution into equation \eqref{eq:convdiff_reaction}, so that:

\begin{equation}
    f(x,y)=
    -\varepsilon\Delta u(x,y)
    +\mathbf{b}\cdot\nabla u(x,y)
    +\kappa u(x,y).
    \label{eq:convdiff_source}
\end{equation}

The low value of the diffusion coefficient favours the appearance of large gradients, while the hyperbolic term introduces an abrupt interior transition whose position varies periodically along the $x$ direction. The presence of the factor $\sin(4\pi x)$ thus gives the front a wavy geometry, adding a further difficulty to the numerical approximation of the solution.

\begin{table}[htbp]
\centering
\caption{Numerical results for the
convection-diffusion problem with a very steep interior front. Values from a reconstruction of the experiment (20,000 epochs, seed 42); no code was supplied for this example.}
\label{tab:convection-diffusion-raide}
\begin{tabular}{lc}
\toprule
\textbf{Architecture} & \textbf{Relative $L^2$ Error} \\
\midrule
PICN & $3.62\times10^{-02}$ \\
\texttt{EA-ChebyKANConv-PICN}  & $ 3.49\times10^{-02}
$ \\
\bottomrule
\end{tabular}
\end{table}

\begin{figure}[htbp]
    \centering
    \includegraphics[width=0.85\linewidth]{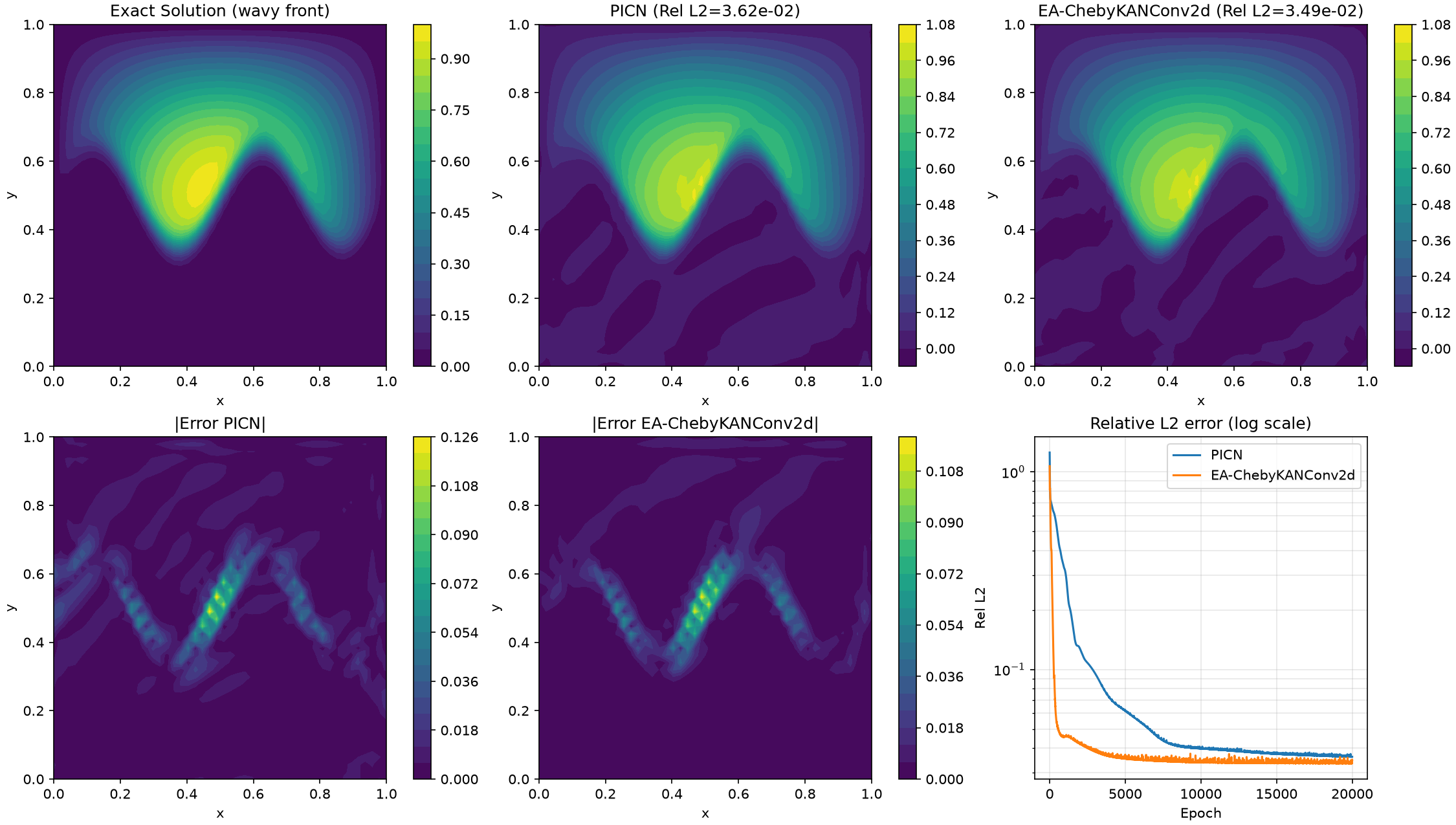}
    \caption{Results of solving the two-dimensional convection-diffusion-reaction problem with a wavy interior front on $\Omega=[0,1]^2$ with the EA-ChebyKANConv2d model. The figure presents the exact solution, the predictions of PICN and of \texttt{EA-ChebyKANConv-PICN} ($d=4$), the corresponding absolute error maps and the evolution of the relative $L^2$ error over the 20,000 epochs. Figure regenerated from the reconstruction of the experiment.}
    \label{fig:EA-ChebyKANConv2D}
\end{figure}
The two architectures are trained for $20\,000$ epochs on a $48 \times 48$ spatial grid using the Adam optimiser with a learning rate fixed at $1\times10^{-4}$. The first architecture \textbf{PICN} consists of a standard convolutional network with three $3 \times 3$ convolutional layers (with padding=1) using the $\tanh$ activation function and following a channel progression of $3 \to 16 \to 16 \to 1$, while the second \textbf{EA-ChebyKANConv-PICN} rests on a more compact structure with three EA-ChebyKANConv2d layers ($3 \times 3$ kernels, padding=1) with a channel progression of $3 \to 8 \to 8 \to 1$ and Chebyshev polynomials of degree $d = 4$. The comparison of the solutions and the corresponding errors is presented in Figure~\ref{fig:EA-ChebyKANConv2D}. The experiment was reconstructed for this version, as no code was supplied: the source term was derived symbolically from the exact solution, and the boundary loss weight ($25\times$) follows the convention of the other examples, since the paper does not state it. The re-run gives relative $L^2$ errors of $3.62\times10^{-2}$ for PICN and $3.49\times10^{-2}$ for EA-ChebyKANConv-PICN, a reduction of $3.6\,\%$.

\subsubsection*{Global Discussion and Synthesis of the Results}

Across the benchmarks presented, replacing the standard \texttt{CNN} convolutions by EA-ChebyKANConv2d within the \textbf{PICN} framework reduced the relative $L^2$ error in all six tabulated comparisons, by 4--71\%, with the smallest gains on stiff convection-dominated cases, while often using a more compact architecture (fewer channels or layers) and a moderate polynomial degree ($d=3$, $d=4$ or $d=5$). These are single runs with no repeats or uncertainty estimates; five of the six tabulated comparisons are PDEs and one --- the oscillatory example --- is function approximation.

This improvement is clearest when the solution contains multi-frequency patterns or nonlinear/elliptic operators treated on regular domains (oscillatory approximation, Helmholtz, bird-shaped domain). Conversely, on the stiffest low-diffusion cases ($\varepsilon = 0.004$ steep front and the convection-diffusion-reaction problem with a wavy front), the gap narrows, while the corrected $\varepsilon = 0.015$ convection-diffusion re-run shows a large gain ($-48.7\,\%$): the narrow boundary layers, steep gradients and the weighting of the loss terms limit the reach of purely local adaptation on discrete grids.

The main contribution of EA-ChebyKANConv-PICN therefore lies in local expressivity compared with the classical \texttt{CNN}, using architectures with fewer channels and layers than the PICN baselines; no PICN parameter totals are reported, so compactness in the PDE setting is not measured. The presence of non-zero residual errors in the stiff regimes shows that the local expressivity of the operator must be accompanied by a suitable balancing of the physical formulation and of the sampling in order to reach high accuracy.

\section{Conclusion}

This paper introduces \texttt{EA-ChebyKANConv}, a convolutional extension of \texttt{ChebyKAN} equipped with local adaptive normalisation. The approach aims to strengthen KAN architectures against existing KAN variants (\texttt{ChebyKAN}, \texttt{ConvKAN}). The layer extracts local spatial neighbourhoods, applies adaptive normalisation to each of their components, evaluates a Chebyshev polynomial basis and aggregates the univariate responses via trainable weights. Its tensor formulation integrates directly into automatic differentiation frameworks while offering an explicit expression amenable to formal analysis.
 The mathematical study establishes the additive structure of the operator, the redundancy of the degree-zero terms, the parameter count and the constraints associated with complexity and backpropagation. In particular, a single layer realises a sum of univariate functions applied to the components of the local patch, rather than a general multivariate polynomial map. While the orthogonality of Chebyshev polynomials structures the approximation basis, it does not mechanically entail the statistical decorrelation of the activations, the acceleration of convergence or the systematic improvement of classification accuracy.
 The experimental evaluation is organised around two parts. On the one hand, the experiments on Fashion-MNIST and EuroSAT compare \texttt{EA-ChebyKANConv} with standard convolutions and make it possible to situate its performance with respect to the spline KAN convolutions of Bodner et al., without confusing their protocols or assimilating their metrics to ours. On the other hand, the solution of partial differential equations is carried out within the framework of physics-informed convolutional networks (\textbf{PICN}), opposing the reproduced \textbf{PICN} to the \texttt{EA-ChebyKANConv-PICN} variant, in which the generator is replaced --- in architectures that are also smaller and shallower than the PICN baselines, so that layer type is confounded with depth and width --- while the fixed differential filters and the interpolation operator remain unchanged. \texttt{EA-ChebyKANConv} constitutes the sole architectural contribution claimed; \texttt{EA-ChebyKANConv-PICN} denotes its integration and its evaluation protocol within \textbf{PICN}, and not a distinct architecture.

\section*{Declarations}

\noindent\textbf{Funding:} This research received no external funding.\\
\textbf{Data availability:} \texttt{Fashion-MNIST} and \texttt{EuroSAT} are public datasets.\\

\bibliographystyle{unsrtnat}
\bibliography{references}

\end{document}